\pdfoutput=1
\makeatletter\@ifundefined{ifanonymous}{\newif\ifanonymous\anonymousfalse}{}\makeatother
\documentclass[11pt,a4paper]{article}
\usepackage{labarxiv}
\labauthors{\au{Haomin Luo}{1,2}, \au{Ersha Li}{2,3}}
\labaffils{\af{1}{University of Cambridge}, \af{2}{Models$^2$ AI Lab}, \af{3}{The Hong Kong University of Science and Technology}}
\labitems{%
  \lablinkitem{\faGithub}{https://github.com/hl682}{github.com/hl682}\labsep
  \labmailitem{hl682@cam.ac.uk}\labsep
  \labwebitem{https://www.models2.com}{models2.com}}
\labfootnote{\noindent\itshape Corresponding author: \href{mailto:hl682@cam.ac.uk}{\textcolor{labblue}{hl682@cam.ac.uk}}\\
  \noindent\upshape\textcopyright{} 2026 Models$^2$. All rights reserved.}
\labacknowledgments{%
  This research is funded by Models$^2$ AI and receives funding from the
  Shanghai Municipal \mbox{Government}, the Jiaxing Municipal Government, the Xuhui
  District Government of Shanghai, and the Xiuzhou District Government of Jiaxing.
  The research is supported by the Model Speed Space Large Model Innovation
  Ecosystem Community and the Jiarongshe Artificial Intelligence Incubation Programme.}

\newcommand{\Rdir}{\mathcal{R}_{\mathrm{dir}}}
\newcommand{\Rsnap}{\mathcal{R}_{\mathrm{snap}}}
\newcommand{\Rmmr}{\mathcal{R}_{\mathrm{mmr}}}
\newcommand{\Rrel}{\mathcal{R}_{\mathrm{rel}}}
\newcommand{\Rchrono}{\mathcal{R}_{\mathrm{chrono}}}
\newcommand{\Rvis}{\mathcal{R}_{\mathrm{vis}}}
\newcommand{\Rpad}{\mathcal{R}_{\mathrm{pad}}}

\labtitle{Bounded Visual-Token Memory for Streaming VLMs: Structural Priors, Granularity, and Readout Dilution}

\lababstract{%
Streaming vision-language models (VLMs) must maintain visual evidence online before a user query arrives, operating under strict bounds on both persistent memory bytes and active context tokens. Prevailing caches adapt independent token eviction, cumulative attention, or prototype merging without isolating write policies from spatio-temporal granularity, readout formatting, and frozen decoder ceilings. We formulate post-projector visual-token memory under a hard dual-budget contract ($|\mathcal{M}_t|_{\mathrm{bytes}} \le 2.00\text{ MiB}$, achieving $139{:}1$ compression on $1{,}112$-frame $224\times224$ streams, and active readout $B \le 512$ tokens) and introduce \textbf{Set-Conditioned Event-Evidence Utility Memory (SEU-Mem)}, pairing an uncompressed recent FIFO with a discrete event bank, $16\text{-byte}$ four-scalar temporal headers, bounded $[0,1]^8$ set features, and non-blending \texttt{BoundaryKeep} linking. Across $>280{,}000$ streaming QA and diagnostic evaluations on \texttt{Qwen2.5-VL-3B-Instruct} spanning four-regime stress panels, \textsc{EgoSchema-500}, and \textsc{StreamingBench-1375}, three empirical laws emerge. \textbf{First}, eliminating sequential index truncation and hidden $\tanh$ feature saturation ($93.75\%\to 0.00\%$) lifts our zero-parameter \textsc{SEU-Prior} to $43.75\%$ (\textsc{Main-96}), $33.72\%$ (\textsc{T1-952}), and $47.20\%$ (\textsc{EgoSchema-500}); $10$-seed counterfactual policy learning raises internal recurrence exactness ($44.17\%\to 65.83\%$) yet shifts downstream QA by at most $1.20\text{ pp}$. \textbf{Second}, iso-byte spatial-to-temporal pooling ($64\to 16$ tokens/slot, $7\to 25$ timepoints at $3.09\text{ ms/frame}$) lifts all six policy families on \textsc{EgoSchema-500} ($+1.40$ to $+3.60\text{ pp}$; exact-$448$-token check $+3.00\text{ pp}$) while improving discrete-slot policies ($+1.00$ to $+10.77\text{ pp}$) and degrading prototype mergers (\textsc{KeyRec} $-2.05\text{ pp}$, \textsc{SelectStream} $-4.41\text{ pp}$) on \textsc{T1-952}. \textbf{Third}, doubling storage ($S{=}512\to 1{,}024$) raises cue retention ($30.94\%\to 40.83\%$) but drops accuracy by $-7.61\text{ pp}$ via softmax dilution, whereas pure-visual MMR readout ($128$ tokens) gains $+3.12$ to $+7.81\text{ pp}$ and in-budget relational text triggers visual displacement ($-14.58\text{ pp}$) and numeric interference ($-62.50\text{ pp}$).}

\labkeywords{Streaming Vision-Language Models, Bounded Visual Memory, Spatio-Temporal Token Granularity, Readout Attention Dilution, Credit Assignment}

\begin{document}
\makelabtitle

\section{Introduction}
\label{sec:intro}

Deploying vision-language models (VLMs) on continuous video streams\textemdash{}such as embodied wearable assistants, mobile robots, and live workplace monitors\textemdash{}imposes an uncompromising systems constraint \citep{lin2024streamingbench,bai2025qwen25vl,xu2026streamingvlm}. Visual frames $\mathbf{x}_1, \mathbf{x}_2, \dots, \mathbf{x}_t$ arrive sequentially over arbitrarily long horizons while the user query $q$ remains unknown until an unannounced query step $T_q$ \citep{yang2025streammem,chen2026keyrec}. Retaining every visual token scales memory linearly in $t$ and prefill attention quadratically, rapidly exhausting edge accelerator memory. Practical streaming VLMs must therefore enforce a \emph{dual-budget contract}: a strict persistent memory footprint $|\mathcal{M}_t|_{\mathrm{bytes}} \le S_{\mathrm{bytes}}$ across the entire stream and a bounded active token context $B \le B_{\max}$ exposed to the multimodal language decoder at query time.

Existing approaches adapt heuristics from autoregressive language caching and offline video compression. Sliding windows and attention-sink caches \citep{xiao2024streamingllm,ge2024fastgen} preserve recent fluency at the cost of permanent amnesia once early cues leave the local horizon. Cumulative attention heavy-hitter rules \citep{zhang2023h2o} and core-set clusterers \citep{kim2025infinipot} retain globally salient tokens but remain vulnerable to high-contrast background distractors \citep{darcet2024registers,bui2026dbtrimkv}. Similarity-based prototype mergers \citep{song2024moviechat}, surprise graphs \citep{ge2026selectstream}, and novelty-gated caches \citep{chen2026keyrec} compress recurring frames into blended vectors, risking the erasure of discrete occurrence counts and state-reversal anchors. Meanwhile, episodic reinforcement learning and counterfactual credit-assignment methods \citep{williams1992simple,han2019emr,baxter2001infinite} promise to learn long-horizon retention policies directly from downstream question-answering rewards.

When these designs are evaluated end-to-end on isolated benchmarks, four distinct mechanisms are routinely conflated: (i)~the \emph{online write rule} (structural priors versus learned terminal credit assignment), (ii)~the \emph{spatio-temporal allocation} of a fixed byte budget between per-frame spatial detail and historical slot count, (iii)~the \emph{query-time readout interface} mapping stored memory into a bounded context window, and (iv)~the \emph{intrinsic reasoning ceiling} of the frozen VLM decoder itself \citep{schaeffer2023emergent,tong2024cambrian}. Without isolating each factor under strict causal and byte-accounting controls, apparent gains from learned policies or metadata prompts can stem from low-index truncation biases, future-horizon timestamp leaks, active-token count shifts, or option-order priors.

\begin{labfigure}[!t]{Overview of our dual-budget streaming framework and three empirical laws. \textbf{(a)}~Frames arrive causally without query access under a $2.00\text{ MiB}$ persistent memory cap ($139{:}1$ compression on $1{,}112$-frame $224\times224$ streams) and a $B\le 512$ active readout cap across four diagnostic regimes (\textsc{R1}--\textsc{R4}) and real-world benchmarks. \textbf{(b)}~Deconfounding sequential index bias and hidden $\tanh$ saturation reveals that a zero-parameter structural prior matches $10$-seed counterfactual policy learning ($|\Delta|\le 1.20\text{ pp}$). \textbf{(c)}~Under an iso-byte $2.00\text{ MiB}$ cap, pooling historical slots ($64\to 16$ tokens, expanding horizon $7\to 25$ timepoints) lifts all six policy families on \textsc{EgoSchema-500} while splitting discrete-slot gains from prototype-merging losses on \textsc{T1-952}. \textbf{(d)}~Expanding storage from $S=512$ to $1{,}024$ raises retained evidence ($30.9\%\to 40.8\%$) yet reduces direct-readout QA by $-7.6\text{ pp}$ via softmax dilution, whereas query-time MMR compression ($B_{\mathrm{vis}}=128$) recovers $+6.7\text{ pp}$ over $S=512$ \textsc{SEU} and lifts \textsc{KeyRec} to $46.4\%$.}{fig:teaser}
\labincludegraphics[\linewidth]{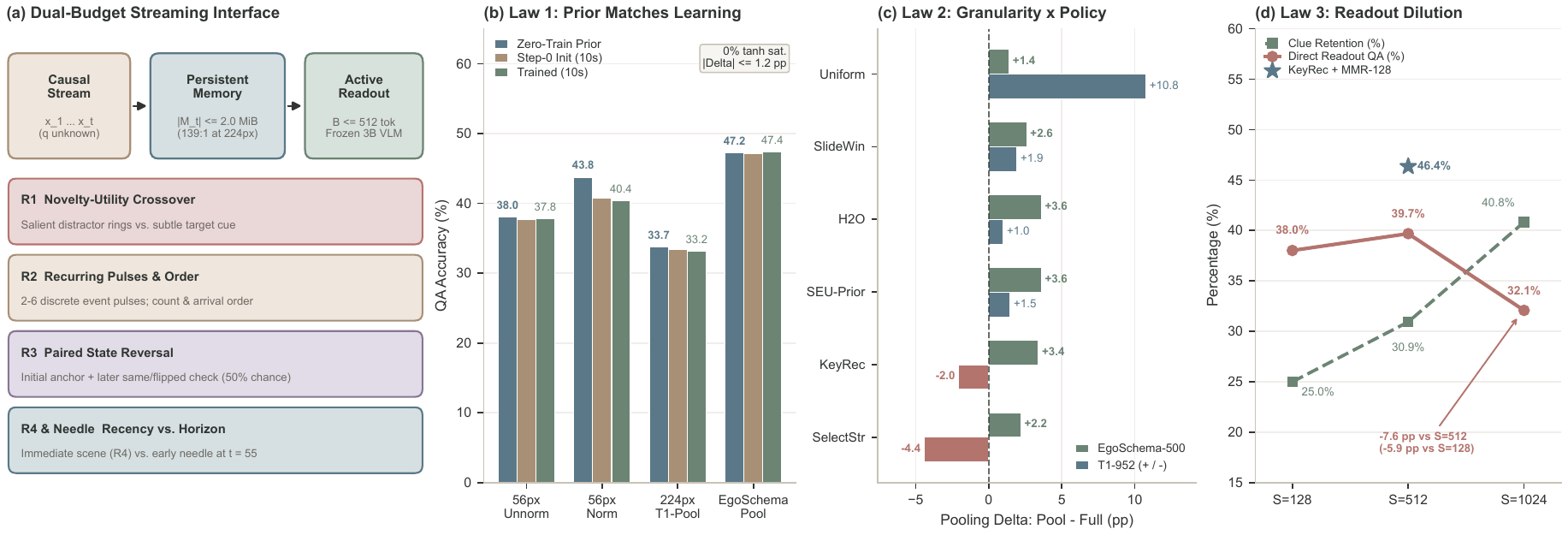}
\end{labfigure}

In this paper, we conduct a controlled mechanistic study of post-projector streaming visual-token memory and introduce \textbf{Set-Conditioned Event-Evidence Utility Memory (SEU-Mem)} as an explicit, auditable architecture for bounded streaming inference. Operating on frozen \texttt{Qwen2.5-VL-3B-Instruct} visual representations under a hard $2.00\text{ MiB}$ persistent state cap and a $B \le 512$ active readout cap, SEU-Mem partitions memory into an uncompressed recent FIFO buffer and a discrete historical event bank. Each historical slot pairs visual patch embeddings with a compact $16\text{-byte}$ four-scalar temporal header tracking start time, latest recurrence time, discrete recurrence count, and boundary transition distance. Online write competition acts over a position-symmetric $K+1$ set augmented with a conditional \texttt{BoundaryKeep} link action that preserves initial and terminal half-slot tokens without lossy vector averaging, scored by bounded $[0,1]^8$ query-agnostic set features.

Evaluating SEU-Mem alongside seven causal and non-causal baselines across more than $280{,}000$ streaming QA and diagnostic evaluations\textemdash{}spanning $56\times56$ (\textsc{Main-96}, \textsc{Needle-48}) and $224\times224$ (\textsc{T1-952}) four-regime temporal stress suites, \textsc{EgoSchema-500} \citep{mangalam2024egoschema}, and \textsc{StreamingBench-1375} \citep{lin2024streamingbench}\textemdash{}yields three principal findings (Figure~\ref{fig:teaser}):
\begin{enumerate}
    \item \textbf{Structural Priors Govern Online Retention Over Sparse Terminal Credit Assignment (Section~\ref{sec:credit}).} Deconfounding streaming policy optimization exposes two major traps: sequential candidate truncation concentrates $25.35\%$ of writes into the lowest quarter of slots (collapsing online evaluation to $0$ historical writes), and unnormalized pairwise $L_2$ slot distances ($\mathrm{P50}=97.63$) saturate $93.75\%$ of hidden $\tanh$ units. Normalizing all eight set features into $[0,1]$ eliminates saturation ($0.00\%$, $100\%$ active parameter updates) and lifts our zero-parameter \textsc{SEU-Prior} to $43.75\%$ on \textsc{Main-96} ($79.17\%$ on \textsc{Needle-48}), $33.72\%$ on \textsc{T1-952}, and $47.20\%$ on \textsc{EgoSchema-500}. Across $10$ seeds and $22{,}320$ archived updates, terminal leave-one-out and pairwise counterfactual training substantially sharpens internal recurrence tracking (matched-slot count exactness $44.17\%\to 65.83\%$, MAE $1.40\to 0.81$; paired-cue retention $21.25\%\to 35.00\%$), yet downstream QA remains within $[-1.20, +0.30]\text{ pp}$ of step-$0$ initialization because a single delayed terminal scalar over $>1{,}000$ write steps cannot overcome frozen decoder bottlenecks.
    \item \textbf{Iso-Byte Spatio-Temporal Granularity Interacts Strongly with Policy Mechanics (Section~\ref{sec:granularity}).} At $224\times224$ ($64$ tokens/frame), a $2.00\text{ MiB}$ cap permits only $7$ full frames ($448$ tokens). Compressing historical slots via salience-plus-mean pooling ($64\to 16$ tokens/slot while keeping $2$ uncompressed recent frames) expands coverage from $7$ to $25$ timepoints ($22$ at exact $448$-token parity) at $3.09\text{ ms/frame}$ write latency\textemdash{}$23\times$ faster than attention-accumulating \textsc{H2O} ($72.49\text{ ms/frame}$). Pooling consistently improves long-horizon \textsc{EgoSchema-500} across all six policy families ($+1.40$ to $+3.60\text{ pp}$; exact-$448$ \textsc{SEU-Prior} $+3.00\text{ pp}$), stays neutral on recency-skewed \textsc{StreamingBench-1375} when recent frames are preserved, and bifurcates \textsc{T1-952}: discrete-slot policies gain ($+1.00$ to $+10.77\text{ pp}$), whereas similarity-merging policies degrade (\textsc{KeyRec} $-2.05\text{ pp}$, \textsc{SelectStream} $-4.41\text{ pp}$) because patch sorting disrupts running prototype alignment.
    \item \textbf{Storage Retention Decouples from Readout Utilization Under Bounded Contexts (Section~\ref{sec:readout}).} Increasing storage from $S=512$ to $1{,}024$ slots raises retained cue coverage ($30.94\%\to 40.83\%$) but drops direct-readout accuracy by $-7.61\text{ pp}$ due to softmax distractor dilution, formalized by a bounded-capacity attention-mass lemma. Compressing $512$-slot snapshots into $128$ pure-visual tokens via query-conditioned Maximal Marginal Relevance ($\Rmmr$) improves \textsc{KeyRec} to $46.35\%$ ($+3.12\text{ pp}$) and \textsc{InfiniPot-V} by $+7.81\text{ pp}$. Conversely, a four-step additive readout decomposition ($\Rdir\to\Rchrono\to\Rvis\to\Rpad\to\Rrel$) proves that spending active budget on relational text and header vectors hurts multiple-choice QA primarily through visual slot truncation ($\Delta_{\mathrm{trunc}}=-9.38\text{ pp}$ on \textsc{KeyRec}) and triggers catastrophic numeric lexical interference on digit generation ($\Delta_{\mathrm{sem}}=-62.50\text{ pp}$). Offline oracle frame-selection and option-swap audits further isolate frozen $3\text{B}$ decoder ceilings on state reversal ($100\%$ semantic \texttt{`same'} bias) and multi-instance counting ($28.99\%$ oracle accuracy).
\end{enumerate}

\section{Related Work}
\label{sec:related}

\paragraph{Streaming Caches, Attention Sinks, and Token Dilution.}
Maintaining bounded context over long sequences has been extensively studied in autoregressive language and vision models. \citet{xiao2024streamingllm} showed that retaining initial ``attention sink'' tokens alongside a rolling local window stabilizes sliding-window perplexity, while \citet{ge2024fastgen} profiled heterogeneous attention heads to tailor cache retention per head structure. In Vision Transformers, \citet{darcet2024registers} demonstrated that models repurpose low-information background patches as high-norm global scratchpads, creating salient visual artifacts unless explicit register tokens are provided. For KV eviction, Heavy-Hitter Oracle (H2O) \citep{zhang2023h2o} accumulates attention mass, whereas \citet{bui2026dbtrimkv} proved theoretically that near-tie background tokens dilute softmax attention mass during full-cache decoding, motivating query-aware pruning and Monte Carlo importance estimation \citep{bilal2026lorekv}. Streaming video KV architectures\textemdash{}including ReKV \citep{di2025rekv}, StreamMem \citep{yang2025streammem}, InfiniPot-V \citep{kim2025infinipot}, StreamingVLM \citep{xu2026streamingvlm}, LiveVLM \citep{ning2026livevlm}, RetentiveKV \citep{liu2026retentivekv}, and DELTAS \citep{kwon2026deltas}\textemdash{}compress layer-wise KV states or retrieve cached blocks online. Our work operates at the post-projector visual-token interface prior to LLM prefill, isolating universal representation-level laws that govern any downstream VLM context budget without modifying internal decoder attention kernels.

\paragraph{Bounded Video Memory, Prototype Merging, and Adaptive Allocation.}
Long-horizon video understanding frameworks compress visual redundancy through hierarchical memory or token merging \citep{maaz2024videochatgpt,zhang2024longva,tong2024cambrian}. MovieChat \citep{song2024moviechat} applies adjacent cosine-similarity Token Merging (ToMe) in an Atkinson--Shiffrin short/long-term hierarchy; HERMES \citep{zhang2026hermes} and FlashBack \citep{chen2026flashback} trigger episodic consolidations; KeyRec \citep{chen2026keyrec} bounds visual memory to $512$ tokens via novelty gating and weighted prototype updates; and SelectStream \citep{ge2026selectstream} maintains a surprise-driven latent graph. Concurrent streaming VLM studies further explore adaptive token-budget allocation \citep{an2026adaalloc}, query-agnostic structural selection \citep{khatri2026select}, caption-assisted semantic memory \citep{liang2026capmem}, hierarchical indexing \citep{dong2026lohi}, and agentic memory routing \citep{ko2026svmemagent,liu2026memevo}. Unlike prototype-blending caches that overwrite discrete occurrences or agentic pipelines that invoke extra LLM calls per segment, SEU-Mem maintains non-blended boundary tokens alongside $16\text{-byte}$ recurrence headers at $3\text{ ms/frame}$ write latency, and systematically crosses six policy families against spatial-temporal granularity under exact byte parity.

\paragraph{Episodic Credit Assignment and Evaluation Mirages.}
Learning memory write policies via policy gradients \citep{williams1992simple,baxter2001infinite} has been explored in episodic RL \citep{han2019emr,silver2021reward,silver2025experience} and predictive attractor networks \citep{niu2026space}. However, terminal QA supervision arrives only after hundreds or thousands of query-agnostic write decisions. Much as \citet{schaeffer2023emergent} showed that discontinuous evaluation metrics manufacture apparent capability jumps out of smooth internal changes, we show that discrete VLM readout interfaces and frozen $3\text{B}$ decoder priors mask substantial internal improvements in slot retention and recurrence counting.

\section{Bounded Visual-Token Memory and the SEU Architecture}
\label{sec:method}

\subsection{Post-Projector Dual-Budget Streaming Formulation}
\label{sec:formulation}

Let $\mathcal{V} = (\mathbf{x}_1, \mathbf{x}_2, \dots, \mathbf{x}_T)$ denote a causal video stream arriving one frame per step $t \in \{1, \dots, T\}$. A frozen VLM visual encoder and spatial merger $g_\phi$ (\texttt{Qwen2.5-VL-3B-Instruct}; \citealp{bai2025qwen25vl}) maps each frame $\mathbf{x}_t \in \mathbb{R}^{H\times W\times 3}$ into post-projector visual tokens $\mathbf{X}_t = g_\phi(\mathbf{x}_t) \in \mathbb{R}^{m_{\mathrm{raw}}\times d}$ in \texttt{float16} precision ($d = 2048$; $m_{\mathrm{raw}} = 4$ at $56\times56$ and $m_{\mathrm{raw}} = 64$ at $224\times224$). During streaming ($t < T_q$), the memory writer $\mathcal{W}_\theta$ observes \emph{only} $(\mathbf{X}_t, t)$\textemdash{}with strictly zero access to the unrevealed query $q$, answer $y^*$, or total stream length $T$\textemdash{}and updates a persistent state $\mathcal{M}_t = \mathcal{W}_\theta(\mathcal{M}_{t-1}, \mathbf{X}_t, t)$.

At an unannounced query step $T_q$, a readout operator $\mathcal{R}$ formats $\mathcal{M}_{T_q}$ (optionally conditioned on $q$) into a multimodal context sequence $\mathcal{C}_{T_q} = \mathcal{R}(\mathcal{M}_{T_q}, q)$ for the frozen language decoder $f_{\mathrm{dec}}$, which generates $\hat{y} = \arg\max_y f_{\mathrm{dec}}(y \mid \mathcal{C}_{T_q}, q)$. Every causal policy in our study obeys two hard budgets at all $t \le T_q$:
\begin{equation}
|\mathcal{M}_t|_{\mathrm{bytes}} \le S_{\mathrm{bytes}} = 2\text{ MiB}\;\;(2{,}097{,}152\text{ B}), \qquad |\mathcal{C}_{T_q}|_{\mathrm{mem}} \le B = 512\text{ tokens},
\label{eq:dual_budget}
\end{equation}
where $|\mathcal{M}_t|_{\mathrm{bytes}}$ counts \emph{all} resident visual tensors, timestamps, scalar slot headers, previous-candidate buffers, online policy weights, and fixed container overhead ($128\text{ B}$), and $|\mathcal{C}_{T_q}|_{\mathrm{mem}}$ counts all visual and memory-derived tokens injected ahead of the question prompt \citep{chen2026keyrec}. On a $1{,}112$-frame $224\times224$ stream, storing uncompressed \texttt{float16} post-projector tokens requires $1{,}112 \times 64 \times 2048 \times 2 = 291{,}504{,}128\text{ B}$ ($278.0\text{ MiB}$); our $2.00\text{ MiB}$ persistent cap enforces a strict $139{:}1$ compression ratio.

\begin{labfigure}[!t]{End-to-end schematic of \textbf{SEU-Mem} showing strict separation across three phases. \textbf{Top (Online Causal Streaming):} Frozen ViT-merger tokens pass through an uncompressed recent FIFO $\mathcal{R}_t$, optional salience-plus-mean spatial pooling ($64\to 16$ tokens), and novelty gate $\tau_{\mathrm{seg}}$ into a position-symmetric $(K+1)$-slot set $\mathcal{S}_t$ scored by bounded $[0,1]^8$ features and set utility $U_\theta$, executing \texttt{Replace}, \texttt{Discard}, or non-blending \texttt{BoundaryKeep} \texttt{Link}$(k^*)$ on the persistent bank $\mathcal{E}_t$. \textbf{Bottom-Left (Query-Time Readout):} At $t=T_q$, $\Rdir$ feeds chronological visual tokens to the frozen $3\text{B}$ VLM within $B\le 512$, contrasted against pure-visual $\Rmmr$ ($128$ tokens) and relational $\Rrel$. \textbf{Bottom-Right (Offline Training Only):} Leave-one-out and pairwise slot deletions supervise utility regression and full-trajectory REINFORCE without updating VLM weights.}{fig:architecture}
\labincludegraphics[\linewidth]{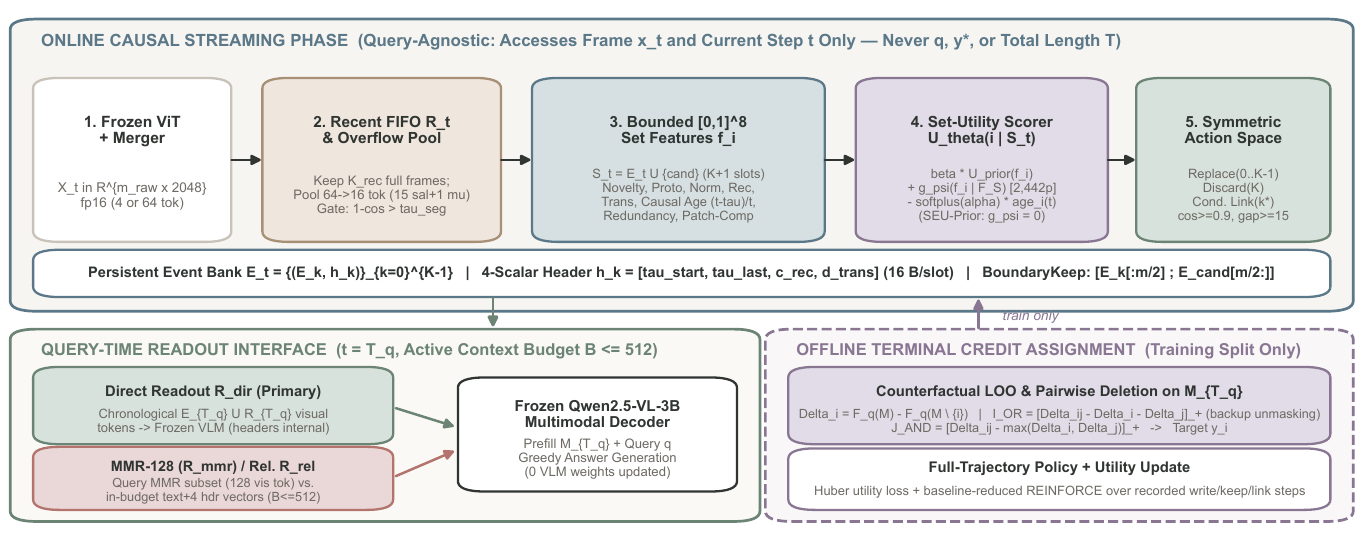}
\end{labfigure}

\subsection{Two-Tier Memory Layout, Salience-Plus-Mean Pooling, and 16-Byte Headers}
\label{sec:layout}

As illustrated in Figure~\ref{fig:architecture}, SEU-Mem partitions $\mathcal{M}_t$ into a rolling recent FIFO buffer $\mathcal{R}_t$ of $K_{\mathrm{rec}}$ uncompressed frames ($\mathbf{X} \in \mathbb{R}^{m_{\mathrm{raw}}\times d}$, guaranteeing loss-free perception of the immediate scene) and a historical event bank $\mathcal{E}_t = \{(\mathbf{E}_k, \mathbf{h}_k)\}_{k=0}^{K-1}$ of $K$ discrete event slots ($\mathbf{E}_k \in \mathbb{R}^{m\times d}$):
\begin{equation}
\mathcal{M}_t = \bigl(\mathcal{R}_t,\, \mathcal{E}_t,\, \mathbf{p}_{\mathrm{prev}}\bigr), \qquad \mathbf{h}_k = \bigl[\tau_{\mathrm{start},k},\, \tau_{\mathrm{last},k},\, c_{\mathrm{rec},k},\, d_{\mathrm{trans},k}\bigr] \in \mathbb{R}^4\;\;(16\text{ B/slot}),
\label{eq:header}
\end{equation}
where $\mathbf{p}_{\mathrm{prev}} \in \mathbb{R}^d$ (\texttt{float16}, $4{,}096\text{ B}$) caches the mean token of the most recently processed overflow frame; $\tau_{\mathrm{start},k}$ and $\tau_{\mathrm{last},k}$ store raw frame indices of first entry and latest link; $c_{\mathrm{rec},k} \in \mathbb{N}_+$ counts discrete recurrences; and $d_{\mathrm{trans},k} \in [0,1]$ records internal boundary-transition cosine distance.

When a new frame $\mathbf{X}_t$ overflows $\mathcal{R}_t$, the oldest recent frame $\mathbf{X}_{\mathrm{old}}$ (from step $t_{\mathrm{cand}}$) is converted into a candidate slot $\mathbf{E}_{\mathrm{cand}} \in \mathbb{R}^{m\times d}$. At $56\times56$ ($m_{\mathrm{raw}}=m=4$), we set $K_{\mathrm{rec}}=32$ ($128$ tokens) and $K=95$ ($380$ tokens; $508$ total tokens, $2{,}096{,}536\text{ B}$ including online weights). At $224\times224$ ($m_{\mathrm{raw}}=64$), we preserve $K_{\mathrm{rec}}=2$ full recent frames ($128$ tokens) and evaluate two iso-byte historical representations:
\begin{itemize}
    \item \textbf{Full-Frame ($m=64$):} $K=5$ historical slots ($7$ total timepoints, $448$ active tokens, $\approx 1.85\text{ MiB}$).
    \item \textbf{Salience-Plus-Mean Pooled ($m=16$):} Given $\mathbf{X}_{\mathrm{old}} \in \mathbb{R}^{64\times d}$ and mean frame vector $\bar{\mathbf{x}} = \frac{1}{64}\sum_{u=1}^{64}\mathbf{X}_{\mathrm{old}}[u]$, we select the $m-1 = 15$ spatial patches with largest temporal salience $s_u = \|\mathbf{X}_{\mathrm{old}}[u] - \mathbf{p}_{\mathrm{prev}}\|_2$ (breaking ties deterministically by patch index) and append $\bar{\mathbf{x}}$ as the $16$-th token:
    \begin{equation}
    \mathbf{E}_{\mathrm{cand}} = \bigl[\mathbf{X}_{\mathrm{old}}[u_1],\, \dots,\, \mathbf{X}_{\mathrm{old}}[u_{15}],\, \bar{\mathbf{x}}\bigr] \in \mathbb{R}^{16\times d}.
    \label{eq:pooling}
    \end{equation}
    Under the $2.00\text{ MiB}$ cap, pooling supports $K=23$ historical slots (\textsc{Pool-496}: $25$ timepoints, $496$ tokens, $2{,}048{,}124\text{ B}$) as well as an exact token-parity variant $K=20$ (\textsc{Pool-448}: $22$ timepoints, $448$ tokens, $1{,}850{,}952\text{ B}$).
\end{itemize}
Before entering bank competition, $\mathbf{E}_{\mathrm{cand}}$ passes a lightweight segment novelty gate $1 - \cos(\bar{\mathbf{e}}_{\mathrm{cand}}, \mathbf{p}_{\mathrm{prev}}) > \tau_{\mathrm{seg}}$ ($\tau_{\mathrm{seg}}=0.005$, selected on a disjoint development split) and updates $\mathbf{p}_{\mathrm{prev}} \leftarrow \bar{\mathbf{e}}_{\mathrm{cand}}$. If $|\mathcal{E}_t| < K$, $(\mathbf{E}_{\mathrm{cand}}, [t_{\mathrm{cand}}, t_{\mathrm{cand}}, 1, 0])$ is appended directly without invoking eviction.

\subsection{Scale-Normalized Set Features, Utility Scoring, and \texorpdfstring{\texttt{BoundaryKeep}}{BoundaryKeep} Linking}
\label{sec:features_actions}

Once the bank is full ($|\mathcal{E}_t| = K$), SEU-Mem forms the position-symmetric candidate set $\mathcal{S}_t = \{0, \dots, K\}$ containing the $K$ resident slots and the incoming candidate at index $K$. Let $\bar{\mathbf{e}}_i = \frac{1}{m}\sum_{u=1}^m \mathbf{E}_i[u]$ denote slot $i$'s mean vector and $\bar{\boldsymbol{\mu}}_{\mathcal{S}} = \frac{1}{K+1}\sum_{j=0}^K \bar{\mathbf{e}}_j$ the set centroid. To prevent unbounded feature magnitudes from saturating nonlinear scoring layers, every slot $i \in \mathcal{S}_t$ is mapped to a strictly causal, query-agnostic unit-interval feature vector $\mathbf{f}_i \in [0,1]^8$:
\begin{equation}
\begin{aligned}
f_{i,0} &= \operatorname{clamp}_{[0,1]}\!\Bigl(\tfrac{1}{2}\bigl(1 - \cos(\bar{\mathbf{e}}_i, \mathbf{p}_{\mathrm{prev}})\bigr)\Bigr), \quad
f_{i,1} = \operatorname{clamp}_{[0,1]}\!\Bigl(\tfrac{1}{2}\bigl(1 - \cos(\bar{\mathbf{e}}_i, \bar{\boldsymbol{\mu}}_{\mathcal{S}})\bigr)\Bigr), \\
f_{i,2} &= \operatorname{clamp}_{[0,1]}\!\Bigl(\tanh\!\Bigl(\tfrac{1}{m\sqrt{d}}\textstyle\sum_{u=1}^m \|\mathbf{E}_i[u]\|_2\Bigr)\Bigr), \quad
f_{i,3} = \operatorname{clamp}_{[0,1]}\!\Bigl(\frac{\log(1 + c_{\mathrm{rec},i})}{\log 16}\Bigr), \\
f_{i,4} &= \operatorname{clamp}_{[0,1]}(d_{\mathrm{trans},i}), \quad
f_{i,5} = \operatorname{clamp}_{[0,1]}\!\Bigl(\frac{\max(t - \tau_{\mathrm{last},i},\, 0)}{\max(t,\, 1)}\Bigr), \\
f_{i,6} &= \operatorname{clamp}_{[0,1]}\!\Bigl(\tfrac{1}{2}\bigl(\max_{j\neq i}\cos(\bar{\mathbf{e}}_i, \bar{\mathbf{e}}_j) + 1\bigr)\Bigr), \\
f_{i,7} &= \max_{j \neq i}\Bigl[\sigma\!\bigl(10(\cos(\bar{\mathbf{e}}_i,\bar{\mathbf{e}}_j)-0.55)\bigr)\, d_{\mathrm{patch}}(i,j)\, \mathbb{I}\bigl(|\tau_{\mathrm{last},i}-\tau_{\mathrm{last},j}| > \Delta_{\min}\bigr)\Bigr],
\end{aligned}
\label{eq:features}
\end{equation}
where $d_{\mathrm{patch}}(i,j) = \frac{1}{2}\bigl(1 - \frac{1}{m}\sum_{u=1}^m \cos(\mathbf{E}_i[u], \mathbf{E}_j[u])\bigr) \in [0,1]$ measures localized patch divergence between globally similar scenes ($\Delta_{\min}=20$ frames) and $f_{i,5}$ normalizes slot age by the \emph{current} step $t$ rather than total video length $T$, preserving strict online causality.

Each slot $i \in \mathcal{S}_t$ receives a set-conditioned retention utility $U_\theta(i \mid \mathcal{S}_t)$ combining an analytical structural prior, a lightweight residual DeepSets scorer $g_\psi$ ($2$-layer $\tanh$ MLP over $[\mathbf{f}_i;\, \frac{1}{K+1}\sum_j \mathbf{f}_j;\, \max_j \mathbf{f}_j] \in \mathbb{R}^{21}$ masking raw age from $g_\psi$, $2{,}442$ online parameters), and a nonnegative age decay:
\begin{equation}
U_\theta(i \mid \mathcal{S}_t) = \beta_{\mathrm{prior}}\bigl(f_{i,0} f_{i,1} + 0.5 f_{i,2} + 0.5 f_{i,3} + f_{i,7} - f_{i,6}\bigr) + g_\psi(\tilde{\mathbf{f}}_i \mid \tilde{\mathbf{F}}_{\mathcal{S}}) - \operatorname{softplus}(\alpha_{\mathrm{age}})\, f_{i,5},
\label{eq:utility}
\end{equation}
with $\beta_{\mathrm{prior}} = 0.5$ and initial $\alpha_{\mathrm{age}} = -4.0$. Setting $g_\psi \equiv 0$ yields the deterministic zero-parameter \textbf{\textsc{SEU-Prior}}, which promotes novel non-redundant events ($f_{i,0}f_{i,1} - f_{i,6}$), informative patch norms ($f_{i,2}$), recurring pulses ($f_{i,3}$), and temporally separated local state changes ($f_{i,7}$).

Eviction competition assigns logits $\ell_i = -U_\theta(i \mid \mathcal{S}_t) / \tau_{\mathrm{act}}$ ($\tau_{\mathrm{act}}=0.5$) to evicting resident slot $i \in \{0,\dots,K-1\}$ (\texttt{Replace}$(i)$ by $\mathbf{E}_K$) and to evicting index $K$ itself (\texttt{Discard}$(K)$, leaving $\mathcal{E}_t$ unchanged). In addition, let $k^* = \arg\max_{k < K}\cos(\bar{\mathbf{e}}_k, \bar{\mathbf{e}}_K)$. Whenever $\cos(\bar{\mathbf{e}}_{k^*}, \bar{\mathbf{e}}_K) \ge 0.90$ and $t_{\mathrm{cand}} - \tau_{\mathrm{last},k^*} \ge 15$, SEU-Mem enables a $(K+2)$-th action \texttt{Link}$(k^*)$ with logit $\ell_{K+1} = \bigl(U_\theta(k^*\mid\mathcal{S}_t) + U_\theta(K\mid\mathcal{S}_t)\bigr)/(2\tau_{\mathrm{act}})$. Executing \texttt{Link}$(k^*)$ updates slot $k^*$ via \textbf{\texttt{BoundaryKeep}} without vector blending:
\begin{equation}
\begin{aligned}
\mathbf{E}_{k^*} &\leftarrow \bigl[\mathbf{E}_{k^*}[:m/2]\;;\; \mathbf{E}_K[m/2:]\bigr], \qquad \tau_{\mathrm{last},k^*} \leftarrow t_{\mathrm{cand}}, \qquad c_{\mathrm{rec},k^*} \leftarrow c_{\mathrm{rec},k^*} + 1, \\
d_{\mathrm{trans},k^*} &\leftarrow \tfrac{1}{2}\bigl(1 - \cos(\overline{\mathbf{E}_{k^*}[:m/2]},\, \overline{\mathbf{E}_{k^*}[m/2:]})\bigr).
\end{aligned}
\label{eq:boundarykeep}
\end{equation}
During evaluation, SEU-Mem executes $\arg\max_a \ell_a$ deterministically; during training, actions are sampled from $\pi_\theta(a \mid \mathcal{S}_t) = \operatorname{softmax}(\boldsymbol{\ell})$.

\paragraph{Concrete Streaming Walkthrough.}
Consider a $1{,}112$-frame stream in which a blue triangle flashes three times ($t \in \{140, 410, 790\}$) amidst high-contrast distracting ring bursts, followed by a query at $T_q = 1{,}112$. (1)~At $t=172$, the $t=140$ pulse exits $\mathcal{R}_t$, passes $\tau_{\mathrm{seg}}$, and enters $\mathcal{E}_t$ as slot $k_0$ with $\mathbf{h}_{k_0} = [140, 140, 1, 0]$. (2)~Subsequent distractor bursts exhibit high pairwise cosine redundancy $f_{i,6} \approx 0.96$, depressing their prior utility below $U_\theta(k_0)$ so they are discarded or overwrite older distractor slots. (3)~When the second and third pulses exit $\mathcal{R}_t$ ($t_{\mathrm{cand}} \in \{410, 790\}$), $\cos(\bar{\mathbf{e}}_{k_0}, \bar{\mathbf{e}}_K) \ge 0.90$ and $t_{\mathrm{cand}} - \tau_{\mathrm{last},k_0} \ge 15$ activate \texttt{Link}$(k_0)$, incrementing $c_{\mathrm{rec},k_0}: 1 \to 2 \to 3$ while preserving initial ($t=140$) and latest ($t=790$) half-slot visual tokens via \texttt{BoundaryKeep}. (4)~At $T_q = 1{,}112$, $\Rdir$ concatenates $\mathcal{E}_{T_q}$ sorted by $\tau_{\mathrm{start}}$ with $\mathcal{R}_{T_q}$ ($B \le 512$ visual tokens) and feeds them directly to the frozen VLM.

\subsection{Offline Terminal Credit Assignment: Backup Unmasking vs.\ Pairwise Excess}
\label{sec:training_obj}

To test whether terminal QA supervision can improve upon \textsc{SEU-Prior}, we evaluate offline policy-gradient and counterfactual utility learning on disjoint synthetic training streams (zero real-benchmark videos are ever used for training). For a training pair $(q, y^*)$, let $F_q(\mathcal{M}) = \frac{1}{|y^*|}\log p_{\mathrm{VLM}}(y^* \mid \Rdir(\mathcal{M}), q)$ denote length-normalized gold answer log-likelihood under the frozen VLM. Over the resident bank slots at $T_q$, we compute leave-one-out (LOO) single-slot drops $\Delta_i = F_q(\mathcal{M}_{T_q}) - F_q(\mathcal{M}_{T_q} \setminus \{i\})$ and, across $8$ prioritized slot pairs among the top-$16$ attention-weighted slots, pairwise deletion drops $\Delta_{ij} = F_q(\mathcal{M}_{T_q}) - F_q(\mathcal{M}_{T_q} \setminus \{i,j\})$.

First-order LOO fails under \emph{redundant backup masking}: if slots $i$ and $j$ hold duplicate copies of an essential cue ($\Delta_{ij} = 2$), deleting either alone leaves the answer intact ($\Delta_i = \Delta_j = 0$). Conversely, for strictly complementary pairs ($\Delta_i = \Delta_j = \Delta_{ij} = 1$), each slot already receives full LOO credit. We therefore separate two nonnegative second-order terms:
\begin{equation}
I_{\mathrm{OR}}(i,j) = \bigl[\Delta_{ij} - \Delta_i - \Delta_j\bigr]_+, \qquad J_{\mathrm{AND}}(i,j) = \bigl[\Delta_{ij} - \max(\Delta_i, \Delta_j)\bigr]_+,
\label{eq:credit_terms}
\end{equation}
and construct per-slot utility targets $y_i = \Delta_i + \frac{1}{2}\max_{j\neq i} I_{\mathrm{OR}}(i,j) + \frac{1}{2}\mathbb{I}_{\mathrm{M\ddot{o}bius}}\max_{j\neq i} J_{\mathrm{AND}}(i,j)$, comparing \textbf{\textsc{SEU-OR}} ($\mathbb{I}_{\mathrm{M\ddot{o}bius}}=0$) against \textbf{\textsc{SEU-M\"obius}} ($\mathbb{I}_{\mathrm{M\ddot{o}bius}}=1$). Parameters $(\psi, \alpha_{\mathrm{age}})$ plus a train-only state-value baseline $V_\omega$ ($161$ parameters; $2{,}603$ total trainable parameters) minimize Huber utility regression plus baseline-reduced full-trajectory REINFORCE \citep{williams1992simple,baxter2001infinite} over all recorded write, discard, and link decisions along the stream.

\section{Structural Priors vs.\ Terminal Credit Assignment}
\label{sec:credit}

\subsection{Experimental Protocol and Diagnostic Suite}
\label{sec:setup_56}

We first isolate online write mechanics and credit assignment on a controlled $56\times56$ streaming suite ($m_{\mathrm{raw}}=4$ tokens/frame, $T=1{,}112$ frames/stream, $S_{\mathrm{bytes}} \le 2.00\text{ MiB}$, $B \le 512$), comprising: (i)~\textbf{\textsc{Main-96}} ($96$ test streams, $24$ per regime across $120$ multi-choice questions, paired with $240$ training and $48$ development streams from disjoint procedural seeds): \textsc{R1} (\emph{Novelty--Utility Crossover}: subtle cue amidst high-contrast distractor rings), \textsc{R2} (\emph{Recurring Pulses \& Order}: $2$--$6$ discrete target recurrences testing exact count and arrival order), \textsc{R3} (\emph{Paired State Reversal}: early anchor object plus late check testing whether orientation stayed \texttt{`same'} or \texttt{`flipped'}), and \textsc{R4} (\emph{Immediate Recency}: scene detail inside the final window); and (ii)~\textbf{\textsc{Needle-48}} ($48$ streams placing a brief numeric cue near $t \approx 55$ queried by open-ended digit generation at $T_q = 1{,}112$).

We compare SEU-Mem against six strict causal baselines\textemdash{}\textsc{Uniform-Stream} (reservoir sampling without knowing $T$), \textsc{SlidingWindow} (most recent $128$ frames), \textsc{H2O} \citep{zhang2023h2o}, \textsc{InfiniPot-V} \citep{kim2025infinipot}, \textsc{SelectStream} \citep{ge2026selectstream}, and \textsc{KeyRec} \citep{chen2026keyrec}\textemdash{}plus a non-causal oracle-horizon reference \textsc{Uniform-Prefix} that divides $[1, T_q]$ evenly using future knowledge of $T_q$. All learned arms are trained across $10$ independent seeds ($\{1001,\dots,1010\}$, $3$ epochs $\times 240 = 720$ updates/seed; $22{,}320$ archived updates across $31$ independent development and confirmation runs) and reported with both $10{,}000$-resample stratified video-level $95\%$ bootstrap confidence intervals and across-seed standard deviations.

\begin{labtable}[!t]{Deconfounded diagnostic accuracy ($\%$) on $56\times56$ \textsc{Main-96} ($96$ streams, $120$ questions) and \textsc{Needle-48} ($48$ streams) under $\Rdir$ ($|\mathcal{M}_t|_{\mathrm{bytes}} \le 2.00\text{ MiB}$, $B \le 512$). Learned arms report $10$-seed means, stratified video $95\%$ CIs, and seed SDs in parentheses. \textsc{KeyRec} is shown both on fresh single-frame encoding (\texttt{b1}) and on the exact shared \texttt{b8} \texttt{float16} tensor cache used by all \textsc{SEU} runs.}{tab:deconfound_ablation}{>{\hsize=2.12\hsize}L >{\hsize=1.42\hsize}C >{\hsize=0.68\hsize}C >{\hsize=0.68\hsize}C >{\hsize=0.68\hsize}C >{\hsize=0.68\hsize}C >{\hsize=0.86\hsize}C >{\hsize=0.88\hsize}C}
\labth{Policy / Mechanistic Arm} & \labth{Main-96 [95\% CI]} & \labth{R1} & \labth{R2} & \labth{R3} & \labth{R4} & \labth{Needle-48} & \labth{Params / Sat.} \\\labheadrule
\textsc{Uniform-Stream} & 27.08 [19.27, 35.42] & 20.83 & 12.50 & 50.00 & 25.00 & 35.42 & 0 / \textemdash{} \\\labrowrule
\textsc{Uniform-Prefix} \emph{(non-causal $T_q$)} & 31.25 [22.92, 40.10] & 20.83 & 16.67 & 50.00 & 37.50 & 58.33 & 0 / \textemdash{} \\\labrowrule
\textsc{SlidingWindow} & 39.58 [30.73, 48.44] & 29.17 & 16.67 & 50.00 & 62.50 & 35.42 & 0 / \textemdash{} \\\labrowrule
\textsc{H2O} \citep{zhang2023h2o} & 38.54 [30.73, 46.88] & 16.67 & 16.67 & 50.00 & 70.83 & 77.08 & 0 / \textemdash{} \\\labrowrule
\textsc{InfiniPot-V} \citep{kim2025infinipot} & 30.21 [21.88, 38.54] & 20.83 & 16.67 & 50.00 & 33.33 & 79.17 & 0 / \textemdash{} \\\labrowrule
\textsc{SelectStream} \citep{ge2026selectstream} & 42.19 [33.85, 50.52] & 29.17 & 14.58 & 50.00 & 75.00 & 79.17 & 0 / \textemdash{} \\\labrowrule
\textsc{KeyRec} (\texttt{b1} fresh / \texttt{b8} cache) & 43.23 / 39.58 & \textbf{41.67} & \textbf{18.75} & 50.00 & 62.5 / 50.0 & \textbf{81.25} & 0 / \textemdash{} \\\labgrouprule
\textsc{Truncated-Executor} \emph{(0 bank writes)} & 42.19 [34.38, 50.00] & 12.50 & 14.58 & 50.00 & \textbf{91.67} & 10.42 & 2,603 / \textemdash{} \\\labrowrule
\textsc{SEU-Unnorm Prior} \emph{(unbounded $L_2$)} & 38.02 [30.73, 45.31] & 25.00 & 14.58 & 50.00 & 62.50 & 35.42 & 0 / 93.8\% \\\labrowrule
\textsc{SEU-Unnorm Full} \emph{(10s; +4 ablations)} & 37.81 [30.42, 45.11] (0.56) & 25.00 & 13.75 & 50.00 & 62.50 & 35.83 & 2,603 / 93.8\% \\\labgrouprule
\textbf{\textsc{SEU-Prior}} \emph{($[0,1]^8$ norm, 0-param)} & \textbf{43.75} [35.42, 51.56] & 37.50 & 16.67 & 50.00 & 70.83 & 79.17 & \textbf{0 / 0.0\%} \\\labrowrule
\textsc{SEU Step-0} \emph{($[0,1]^8$ random init, 10s)} & 40.78 [33.18, 48.23] (1.30) & 29.58 & 16.04 & 50.00 & 67.50 & 78.54 (3.68) & 2,603 / 0.0\% \\\labrowrule
\textsc{SEU-OR BestDev} \emph{(10s)} & 40.36 [32.71, 47.86] (2.23) & 28.33 & 14.79 & 50.00 & 68.33 & 78.33 (4.41) & 2,603 / 0.0\% \\\labrowrule
\textsc{SEU-M\"obius BestDev} \emph{(10s)} & 39.58 [32.03, 47.08] (1.72) & 25.83 & 15.83 & 50.00 & 66.67 & 77.29 (4.55) & 2,603 / 0.0\% \\
\end{labtable}

\subsection{Three Confounds That Mask Streaming Memory Mechanics}
\label{sec:confounds}

Table~\ref{tab:deconfound_ablation} and Figure~\ref{fig:deconfound} expose three distinct confounds that must be eliminated before interpreting streaming memory experiments:

\paragraph{1. Non-Causal Future-Horizon Leakage ($+22.91\text{ pp}$).}
Comparing \textsc{Uniform-Prefix} against strictly causal \textsc{Uniform-Stream} reveals that merely knowing the terminal frame index $T_q$ in advance inflates \textsc{Main-96} accuracy from $27.08\%$ to $31.25\%$ ($+4.17\text{ pp}$) and \textsc{Needle-48} accuracy from $35.42\%$ to $58.33\%$ ($+22.91\text{ pp}$). Every causal method in our framework therefore normalizes temporal features solely by the current step $t$.

\paragraph{2. Sequential Action-Truncation Bias (\textsc{Truncated-Executor}).}
When an action head truncates candidate competition or breaks ties sequentially across bank indices, low-index slots suffer severe disproportionate churn: across $2{,}400$ training streams, sequential index truncation concentrates $25.35\%$ of all writes into the lowest quarter of slots versus $5.95\%$ under random slot permutation (total variation distance $\mathrm{TVD}=0.479$, range $[0.308, 0.682]$). At evaluation time, this degenerate policy (\textsc{Truncated-Executor}) executes \emph{zero historical bank writes} across all $2{,}880$ evaluation episodes, collapsing into a pure $32$-frame ($128$-token) recent window. Paradoxically, avoiding $512$-token readout dilution pushes its \textsc{R4} recency score to $91.67\%$ and inflates aggregate \textsc{Main-96} to $42.19\%$, while causing catastrophic failure on early cues (\textsc{Needle-48} drops to $10.42\%$). Enforcing position-symmetric $(K+1)$-slot competition completely eliminates this pathology.

\paragraph{3. Feature-Scale Saturation in Learned Set Scorers ($93.75\% \to 0.00\%$).}
In our unnormalized parameterization (\textsc{SEU-Unnorm}), replacing bounded patch divergence $f_{i,7}$ with raw pairwise Euclidean slot distance $\min_{j\neq i}\|\operatorname{vec}(\mathbf{E}_i)-\operatorname{vec}(\mathbf{E}_j)\|_2$ produces median feature values of $97.63$ ($\mathrm{P5}\text{--}\mathrm{P95}: [77.46, 121.3]$) alongside $[0, 0.30]$ cosine novelties (Figure~\ref{fig:deconfound}a)\textemdash{}a $>10^3\times$ scale disparity that drives $93.75\%$ of hidden $\tanh$ activations past $|\tanh(\cdot)| > 0.99$. Under this saturation, all six unnormalized ablation arms\textemdash{}\textsc{Prior} ($38.02\%$), \textsc{Step-0} ($37.71\%$), \textsc{Full} ($37.81\%$), \textsc{REINFORCE-Only} ($37.81\%$), \textsc{Write-Only} ($37.81\%$), \textsc{Unsigned-LOO} ($38.02\%$), and \textsc{NoLink} ($38.02\%$)\textemdash{}collapse into an indistinguishable narrow band on both \textsc{Main-96} and \textsc{Needle-48} ($35.42\%$--$35.83\%$), retaining only $29.90\%$ of ground-truth query cues. Mapping all eight features into $[0,1]^8$ via Eq.~\eqref{eq:features} reduces hidden $\tanh$ saturation to \textbf{$0.00\%$} on identical resident states, ensures $100.00\%$ non-zero gradient updates across every layer (\texttt{input}, \texttt{residual}, \texttt{output}, and $\alpha_{\mathrm{age}}$; mean total gradient $L_2$ norm $2.49$, policy gradient norm $1.13$), and lifts zero-parameter \textsc{SEU-Prior} cue retention from $29.90\%$ to \textbf{$65.28\%$}, achieving \textbf{$43.75\%$} on \textsc{Main-96} ($+4.17\text{ pp}$ over matched-cache \textsc{KeyRec} at $39.58\%$, matching fresh-\texttt{b1} \textsc{KeyRec} at $43.23\%$) and \textbf{$79.17\%$} on \textsc{Needle-48}.

\begin{labfigure}[!t]{Feature-scale deconfounding, $12$-arm accuracy forest plot, and internal-versus-decoded counting dissociation. \textbf{(a)}~Empirical feature distributions ($\mathrm{P50}$ and $\mathrm{P5}$--$\mathrm{P95}$ across $1{,}140$ resident slots): unbounded $L_2$ slot distance in \textsc{SEU-Unnorm} ($\mathrm{P50}=97.6$) induces $93.8\%$ $\tanh$ saturation, whereas unit-interval $[0,1]^8$ normalization achieves $0.0\%$ saturation. \textbf{(b)}~\textsc{Main-96} (circles with $95\%$ video CIs) and \textsc{Needle-48} (diamonds) accuracies: \textsc{Truncated-Executor} scores $42.19\%$ via $0$ bank writes ($91.7\%$ on \textsc{R4}) while collapsing to $10.4\%$ on \textsc{Needle-48}; scale-normalized \textsc{SEU-Prior} reaches $43.75\%$ and $79.17\%$ with zero learned parameters. \textbf{(c)}~On \textsc{R2} recurring streams, terminal credit assignment lifts matched-slot header exactness from $44.2\%$ to $65.8\%$ (\textsc{SEU-OR}) while global max-$c_{\mathrm{rec}}$ exactness drops via distractor linking and frozen $3\text{B}$ VLM count QA remains flat ($21.2\%$--$23.8\%$).}{fig:deconfound}
\labincludegraphics[\linewidth]{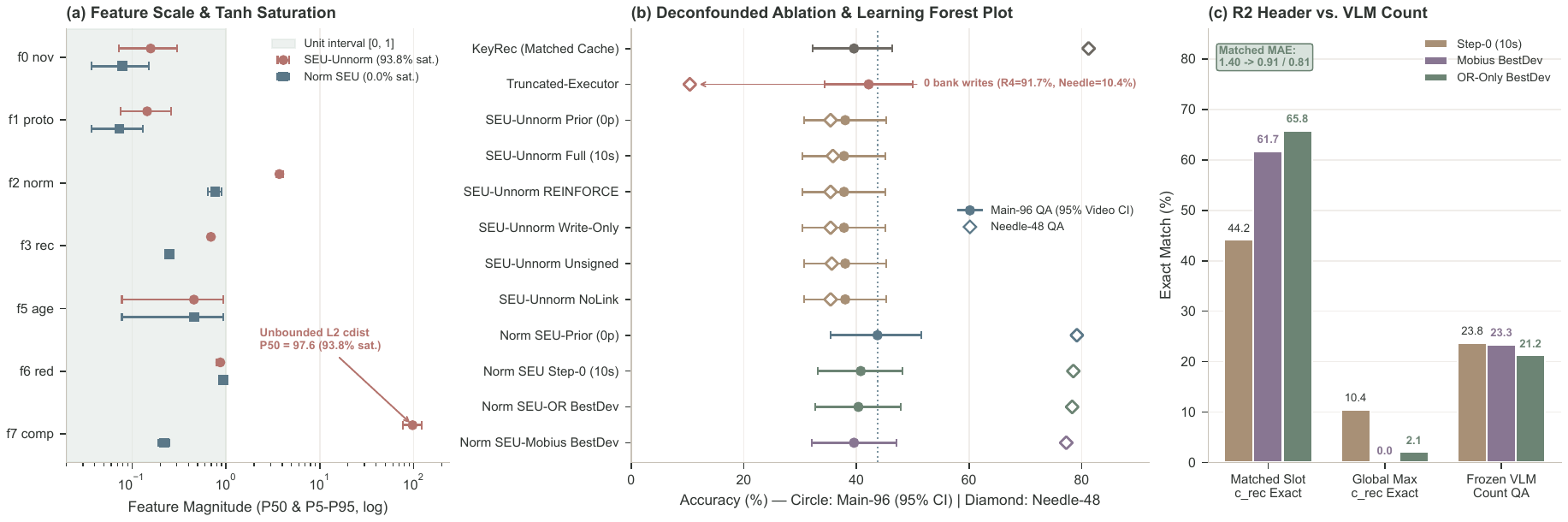}
\end{labfigure}

\subsection{Why Terminal Credit Assignment Improves Internal State Without Lifting VLM QA}
\label{sec:dissociation}

With $\tanh$ saturation completely eliminated ($0.00\%$), does terminal counterfactual policy optimization outperform analytical priors? Comparing $10$ matched seeds before (\textsc{Step-0}) and after development-selected training (\textsc{BestDev}) reveals a crisp mechanistic dissociation between \emph{internal memory state quality} and \emph{downstream frozen-VLM accuracy} (Table~\ref{tab:r2_dissociation} and Figure~\ref{fig:deconfound}c):
\begin{itemize}
    \item \textbf{Substantial Internal State Gains:} Terminal supervision teaches the write policy to retain and link recurring and paired events. Overall query cue retention rises from $69.08\%$ (\textsc{Step-0}) to $70.91\%$ (\textsc{SEU-OR}), paired two-cue retention on \textsc{R3} jumps from $21.25\%$ to \textbf{$35.00\%$} (\textsc{SEU-OR}) and $30.83\%$ (\textsc{SEU-M\"obius}), and on \textsc{R2} slots anchored to ground-truth target events, exact recurrence-count accuracy ($c_{\mathrm{rec},k} = c^*$) surges from $44.17\%$ (\textsc{Step-0}) to \textbf{$65.83\%$} (\textsc{SEU-OR}, MAE $1.400 \to 0.813$) and $61.67\%$ (\textsc{SEU-M\"obius}, MAE $1.400 \to 0.908$).
    \item \textbf{Flat Downstream QA ($|\Delta| \le 1.20\text{ pp}$):} Despite active gradients, \textsc{SEU-OR BestDev} differs from \textsc{Step-0} on \textsc{Main-96} by $-0.42\text{ pp}$ ($95\%$ seed CI $[-1.77, +0.89]$, exact sign-flip $p=0.6172$, $91.75\%$ per-question prediction agreement) and on \textsc{Needle-48} by $-0.21\text{ pp}$ ($p=1.0$, $98.96\%$ agreement). \textsc{SEU-M\"obius BestDev} shifts \textsc{Main-96} by $-1.20\text{ pp}$ ($p=0.0625$), with $\textsc{M\"obius} - \textsc{OR} = -0.78\text{ pp}$ ($p=0.4688$). Adding an untrained random MLP residual $g_\psi$ at \textsc{Step-0} ($40.78\%$) also slightly trails pure zero-parameter \textsc{SEU-Prior} ($43.75\%$) by injecting initial score jitter on \textsc{R1} ($37.50\% \to 29.58\%$).
\end{itemize}

\begin{labtable}[!t]{Internal memory-state metrics versus frozen VLM count decoding on $56\times56$ \textsc{Main-96} ($10$ seeds $\times 24$ streams per regime). \emph{Matched $c_{\mathrm{rec}}$} evaluates slots initialized inside ground-truth target pulses; \emph{Global Max $c_{\mathrm{rec}}$} takes $\max_k c_{\mathrm{rec},k}$ across all $95$ resident slots, exposing background distractor over-linking.}{tab:r2_dissociation}{>{\hsize=1.85\hsize}L >{\hsize=0.83\hsize}C >{\hsize=0.83\hsize}C >{\hsize=0.83\hsize}C >{\hsize=0.83\hsize}C >{\hsize=0.83\hsize}C}
\labth{Scale-Normalized Arm} & \labth{Matched $c_{\mathrm{rec}}$ Exact (\%)} & \labth{Matched $c_{\mathrm{rec}}$ MAE} & \labth{Global Max $c_{\mathrm{rec}}$ MAE} & \labth{R3 Dual-Cue Ret.\ (\%)} & \labth{VLM R2 Count QA (\%)} \\\labheadrule
\textsc{SEU-Prior} \emph{(0-param)} & 16.67 & 2.125 & \textbf{1.917} & 4.17 & \textbf{25.00} \\\labrowrule
\textsc{SEU Step-0} \emph{(10s init)} & 44.17 & 1.400 & 8.912 & 21.25 & 23.75 \\\labrowrule
\textsc{SEU-OR BestDev} \emph{(10s)} & \textbf{65.83} & \textbf{0.813} & 14.720 & \textbf{35.00} & 21.25 \\\labrowrule
\textsc{SEU-M\"obius BestDev} \emph{(10s)} & 61.67 & 0.908 & 16.030 & 30.83 & 23.33 \\
\end{labtable}

Three concrete mechanisms explain why terminal QA gradients fail to beat \textsc{SEU-Prior}. First, \emph{credit signal noise}: across archived counterfactual sweeps, $47.11\%$--$47.46\%$ of single-slot deletions yield negative $\Delta_i < 0$ (median $\Delta_i = 7.4\times 10^{-5}$) because removing a distractor slot slightly sharpens VLM log-likelihood, while $J_{\mathrm{AND}}$ also double-weights redundant OR backup pairs $((0,0,2) \mapsto y_i = 2.0\text{ vs.\ }1.0)$, adding target variance without isolating semantic complementarity. Second, \emph{distractor over-linking}: encouraging \texttt{Link} actions raises recurrence accuracy on true target slots ($65.83\%$) but simultaneously links repetitive background distractors ($99.4\%$ of bank slots have latest endpoints outside target windows, inflating global $\max_k c_{\mathrm{rec},k}$ MAE from $8.91$ to $14.72$--$16.03$). Third, under $\Rdir$, scalar headers remain internal to the writer while the frozen $3\text{B}$ decoder faces severe visual-counting and state-comparison ceilings (Section~\ref{sec:decoder}). Zero-shot transfer of all $10$ normalized checkpoints to $224\times224$ \textsc{T1-952} and \textsc{EgoSchema-500} ($63{,}000$ mode-video evaluations; Appendix~\ref{app:transfer}) confirms the exact same law at high resolution: \textsc{BestDev} minus \textsc{Step-0} is $+0.05\text{ pp}$ ($p=0.900$) on full-frame \textsc{T1-952}, $-0.26\text{ pp}$ ($p=0.047$) on pooled \textsc{T1-952} despite lifting $1{,}000$-frame offset retention from $57.47\%$ to $69.25\%$, $+0.30\text{ pp}$ ($p=0.441$) on full-frame \textsc{EgoSchema-500}, and $+0.26\text{ pp}$ ($p=0.363$) on pooled \textsc{EgoSchema-500}.

\section{Spatio-Temporal Granularity Under Strict Byte Budgets}
\label{sec:granularity}

\subsection{Iso-Byte \texorpdfstring{$224\times224$}{224x224} Cross-Benchmark Design}
\label{sec:setup_224}

At realistic VLM resolution ($224\times224$, $m_{\mathrm{raw}}=64$ post-merger tokens/frame, $262{,}144\text{ B/frame}$), a $2.00\text{ MiB}$ persistent cap severely restricts full-frame storage to at most $7$ frames ($448$ active tokens). Prior work rarely tests whether streaming policies benefit from trading per-slot spatial tokens for temporal horizon under an \emph{identical} byte cap, or whether gains merely reflect giving pooled runs slightly more active tokens ($496$ vs.\ $448$).

We cross all six causal policy families (\textsc{Uniform-Stream}, \textsc{SlidingWindow}, \textsc{H2O}, \textsc{KeyRec}, \textsc{SelectStream}, and \textsc{SEU}) with \textbf{\textsc{Full-Frame}} ($2$ uncompressed recent frames $+ 5$ full $64$-token slots $= 7$ timepoints, $448$ tokens, $\le 1.85\text{ MiB}$), \textbf{\textsc{Pool-496}} ($2$ uncompressed recent frames $+ 23$ salience-plus-mean $16$-token slots $= 25$ timepoints, $496$ tokens, $\le 1.95\text{ MiB}$), and exact active-token parity \textbf{\textsc{Pool-448}} ($2$ recent $+ 20$ pooled slots $= 22$ timepoints, exact $448$ tokens, $\le 1.77\text{ MiB}$). Across $66$ model-granularity modes and $1{,}855$ videos ($205{,}458$ QA evaluations, zero missing predictions), we evaluate three complementary $224\times224$ benchmarks:
\begin{enumerate}
    \item \textbf{\textsc{EgoSchema-500}} \citep{mangalam2024egoschema}: $500$ three-minute egocentric videos ($180$ frames at $1\text{ fps}$, $5$-way QA) requiring multi-minute narrative synthesis.
    \item \textbf{\textsc{StreamingBench-1375}} \citep{lin2024streamingbench}: $355$ real-world videos with $1{,}375$ live timestamped queries ($3.87$ queries/video, causal prefix encoded strictly up to each query timestamp) spanning five official mutually exclusive tasks: \emph{Action Recognition} ($353$), \emph{Object Recognition} ($367$), \emph{Attribute Recognition} ($303$), \emph{Counting} ($193$), and \emph{Event Understanding} ($159$).
    \item \textbf{\textsc{T1-952}}: $952$ four-regime $224\times224$ stress streams ($238$ videos/regime, $T=1{,}112$ frames, $1{,}190$ questions) testing $1{,}000$-frame retention alongside fine spatial state discrimination.
\end{enumerate}

\begin{labtable}[!t]{Iso-byte ($\le 2.00\text{ MiB}$, $B \le 512$) spatio-temporal granularity matrix at $224\times224$ across \textsc{EgoSchema-500}, \textsc{StreamingBench-1375}, and \textsc{T1-952}, plus decoupled memory-write latency (excluding the shared $31.38\text{ ms/frame}$ frozen ViT-merger encode). \textsc{Pool-448} enforces exact $448$-token active readout parity with \textsc{Full-Frame}.}{tab:granularity_matrix}{>{\hsize=1.84\hsize}L >{\hsize=0.82\hsize}C >{\hsize=0.86\hsize}C >{\hsize=0.88\hsize}C >{\hsize=0.82\hsize}C >{\hsize=0.82\hsize}C >{\hsize=0.82\hsize}C >{\hsize=1.18\hsize}C >{\hsize=0.96\hsize}C}
\labth{Policy Family} & \labth{Ego Full} & \labth{Ego Pool} & \labth{Ego P-448} & \labth{SB Full} & \labth{SB Pool} & \labth{T1 Full} & \labth{T1 Pool ($\Delta$ pp)} & \labth{Write ms/f} \\\labheadrule
\textsc{Uniform-Stream} & \textbf{45.60} & 47.00 & 45.40$^\dagger$ & 62.11 & 65.53 & 20.80 & 31.57 (\textbf{+10.77}) & 0.46 \\\labrowrule
\textsc{SlidingWindow} & 43.80 & 46.40 & \textemdash{} & \textbf{68.51} & 67.49 & 29.99 & 31.93 (+1.94) & \textbf{0.39} \\\labrowrule
\textsc{H2O} \citep{zhang2023h2o} & 43.40 & 47.00 & \textemdash{} & 64.73 & \textbf{68.29} & 31.04 & 32.04 (+1.00) & 72.49 \\\labrowrule
\textsc{KeyRec} \citep{chen2026keyrec} & 42.00 & 45.40 & 45.00 & 67.56 & 67.49$^\ddagger$ & 33.72 & 31.67 (\textcolor{labterracotta}{\textbf{$-$2.05}}) & 7.93 \\\labrowrule
\textsc{SelectStream} \citep{ge2026selectstream} & 41.40 & 43.60 & \textemdash{} & 60.73 & 65.02 & \textbf{34.14} & 29.73 (\textcolor{labterracotta}{\textbf{$-$4.41}}) & 0.66 \\\labgrouprule
\textsc{SEU-Unnorm Prior} \emph{(0p)} & 43.80 & \textbf{47.40} & \textbf{46.80} & 65.60 & 65.31 & 30.88 & 32.35 (+1.47) & 3.09 \\\labrowrule
\textsc{SEU-Unnorm Trained} \emph{(10s)} & 44.60 & 47.12 & 46.50 & 65.37 & 65.24 & 30.92 & 32.27 (+1.35) & 2.76 \\\labrowrule
\textbf{\textsc{SEU-Prior}} \emph{($[0,1]^8$, 0p)} & 44.80 & 47.20 & \textemdash{} & \textemdash{} & \textemdash{} & 33.19 & \textbf{33.72} (+0.53) & 3.09 \\\labrowrule
\textbf{\textsc{SEU-Trained}} \emph{($[0,1]^8$, 10s)} & 44.80 & \textbf{47.38} & \textemdash{} & \textemdash{} & \textemdash{} & 32.77 & 33.16 (+0.39) & 2.76 \\
\end{labtable}

\subsection{Policy--Granularity Interaction and Exact-Token Parity}
\label{sec:granularity_findings}

Table~\ref{tab:granularity_matrix} and Figure~\ref{fig:granularity} demonstrate that spatial-to-temporal reallocation is not a uniform additive trick, but interacts predictably with both benchmark temporal structure and policy write mechanics:

\paragraph{1. Universal Horizon Gain on \textsc{EgoSchema-500} (Verified at Exact $448$-Token Parity).}
Expanding memory coverage from $7$ full frames to $25$ pooled timepoints improves \emph{every} policy family on three-minute egocentric reasoning: $+1.40\text{ pp}$ on \textsc{Uniform-Stream}, $+2.60\text{ pp}$ on \textsc{SlidingWindow}, $+3.60\text{ pp}$ ($95\%$ CI $[+0.80, +6.60]$) on \textsc{H2O}, $+3.40\text{ pp}$ ($[+0.60, +6.20]$) on \textsc{KeyRec}, $+2.20\text{ pp}$ on \textsc{SelectStream}, and $+3.60\text{ pp}$ ($[+0.80, +6.40]$) on \textsc{SEU-Unnorm Prior} ($47.40\%$), while scale-normalized \textsc{SEU-Prior} ($47.20\%$) and $10$-seed \textsc{SEU-Trained} ($47.38\% \pm 0.58\%$) reach the top overall accuracy. Crucially, our \textsc{Pool-448} control proves that this gain comes from \emph{temporal horizon expansion} rather than the $+48$ extra readout tokens in \textsc{Pool-496}: at exact $448$-token readout parity across all $500/500$ videos, \textsc{SEU-Pool-448} gains $+3.00\text{ pp}$ over \textsc{Full-Frame} ($46.80\%$ vs.\ $43.80\%$; \textsc{KeyRec-Pool-448} gains $+3.00\text{ pp}$ to $45.00\%$), accounting for $83\%$ of the \textsc{Pool-496} improvement ($496 - 448 = +0.60\text{ pp}$, $95\%$ CI $[-0.60, +1.80]$).\footnote{$^\dagger$Under causal reservoir strides on $180$-frame streams, \textsc{Uniform-Stream-Pool-448} populates $14$ historical slots ($320$ active tokens). $^\ddagger$\textsc{KeyRec-Pool-448} reaches $68.36\%$ on \textsc{StreamingBench-1375} ($+0.80\text{ pp}$ over \textsc{Full-Frame}).}

\begin{labfigure}[!t]{Cross-benchmark granularity interaction and decoupled online write efficiency at $224\times224$ ($\le 2.00\text{ MiB}$). \textbf{(a)}~On \textsc{EgoSchema-500}, pooling ($64\to 16$ tokens/slot) lifts all six policy families; blue triangles (\textsc{Pool-448}) verify that gains persist at exact $448$-token active readout parity, and purple diamonds mark scale-normalized \textsc{SEU} ($47.38\%$). \textbf{(b)}~On \textsc{StreamingBench-1375}, two-tier pooling rescues recency-starved baselines (\textsc{Uniform} $+3.42\text{ pp}$, \textsc{H2O} $+3.56\text{ pp}$, \textsc{SelectStream} $+4.29\text{ pp}$) while policies that already retain uncompressed recent frames remain stable (\textsc{SlidingWindow} $68.51\%$, \textsc{KeyRec-Pool-448} $68.36\%$). \textbf{(c)}~On \textsc{T1-952}, discrete-slot policies improve under pooling (\textsc{Uniform} $+10.77\text{ pp}$; normalized \textsc{SEU-Prior} $33.72\%$), whereas prototype-merging policies drop significantly (\textsc{KeyRec} $-2.05\text{ pp}$, \textsc{SelectStream} $-4.41\text{ pp}$). \textbf{(d)}~Decoupled memory-write latency versus \textsc{EgoSchema-500} accuracy: \textsc{SEU} ($2.76$--$3.09\text{ ms/frame}$) sits on the accuracy--latency Pareto frontier, $23\times$ faster than \textsc{H2O} ($72.49\text{ ms/frame}$).}{fig:granularity}
\labincludegraphics[\linewidth]{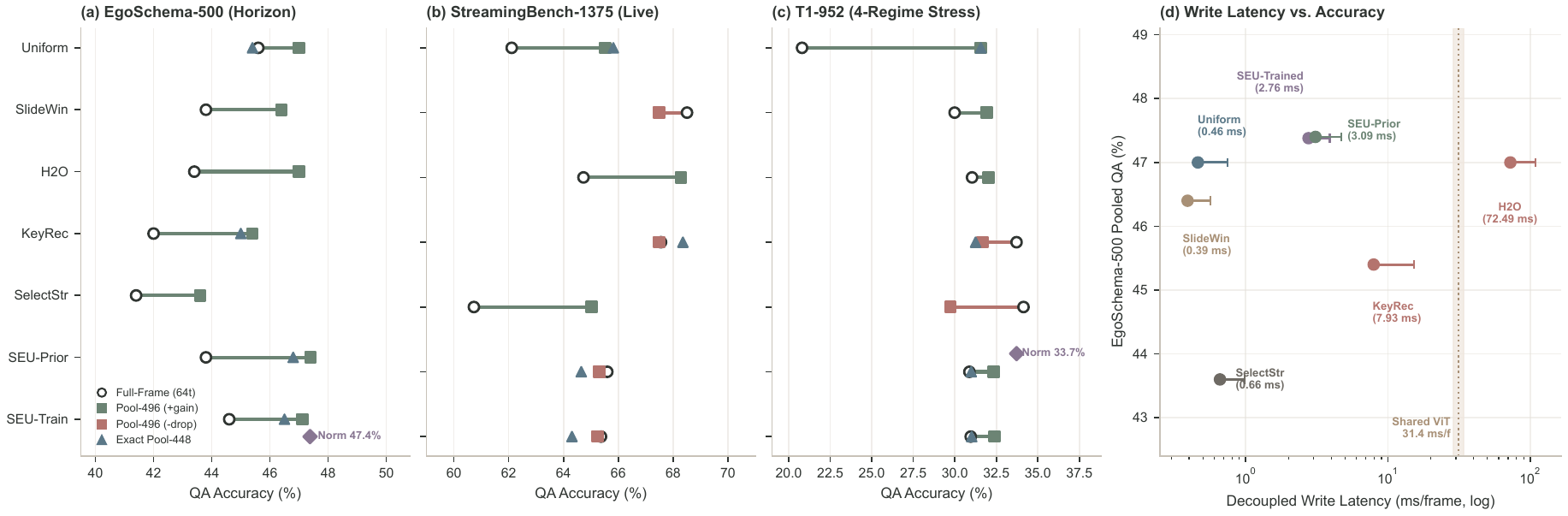}
\end{labfigure}

\paragraph{2. Recency Protection vs.\ Spatial Object Detail on \textsc{StreamingBench-1375}.}
Live real-world queries in \textsc{StreamingBench-1375} strongly weight immediate perception ($976/1{,}375$ questions probe real-time attributes, objects, or actions near $T_q$). Consequently, \textsc{SlidingWindow} leads full-frame accuracy ($68.51\%$), followed by \textsc{KeyRec} ($67.56\%$) and \textsc{SEU-Prior} ($65.60\%$). Transitioning single-pool baselines into our two-tier pooled layout ($2$ full recent frames $+ 23$ pooled historical slots) delivers statistically significant gains for recency-starved policies\textemdash{}\textsc{Uniform-Stream} $+3.42\text{ pp}$ (Holm-adjusted $p=0.0076$), \textsc{H2O} $+3.56\text{ pp}$ ($68.29\%$, Holm $p=0.0077$), and \textsc{SelectStream} $+4.29\text{ pp}$ (Holm $p=0.0034$)\textemdash{}while keeping two-tier \textsc{SEU} essentially invariant ($-0.29\text{ pp}$ on \textsc{Prior}, $-0.13\text{ pp}$ on \textsc{Trained}). Official subtask decomposition (Appendix~\ref{app:streamingbench}) shows an interpretable trade-off inside \textsc{SEU}: pooling boosts multi-step \emph{Event Understanding} by $+3.77\text{ pp}$ ($64.78\%\to 68.55\%$) and \emph{Attribute Recognition} by $+1.32\text{ pp}$ ($75.25\%\to 76.57\%$), offset by $-2.73\text{ pp}$ on fine-grained \emph{Object Recognition} ($72.48\%\to 69.75\%$).

\paragraph{3. Discrete Slots vs.\ Prototype Merging on \textsc{T1-952}.}
On $1{,}112$-frame four-regime streams, pooling sharply bifurcates policy families by write mechanism (Figure~\ref{fig:granularity}c). Discrete-slot policies uniformly improve as temporal horizon expands from $7$ to $25$ slots: \textsc{Uniform-Stream} surges $+10.77\text{ pp}$ ($20.80\%\to 31.57\%$, Holm $p=6.1\times 10^{-16}$), \textsc{SlidingWindow} $+1.94\text{ pp}$, \textsc{H2O} $+1.00\text{ pp}$, and \textsc{SEU-Unnorm Prior} $+1.47\text{ pp}$. Scale-normalized \textsc{SEU-Prior} reaches \textbf{$33.19\%$} full-frame ($75.49\%$ cue retention, $41.78\%$ at $1{,}000$-frame offset, versus $26.80\%$ and $0.00\%$ unnormalized) and \textbf{$33.72\%$} pooled ($77.68\%$ retention; $100.00\%$ cue retention on $224\times224$ \textsc{Needle-48}). In stark contrast, prototype-merging policies \emph{degrade} under salience-sorted pooling: \textsc{KeyRec} drops $-2.05\text{ pp}$ ($95\%$ CI $[-3.62, -0.47]$, cue retention $75.6\%\to 58.5\%$, $1{,}000$-frame offset retention $98.3\%\to 45.6\%$) and \textsc{SelectStream} drops $-4.41\text{ pp}$ ($[-6.15, -2.63]$, Holm $p=4.7\times 10^{-4}$, retention $71.8\%\to 35.1\%$). Sorting top-$15$ patches by frame-to-frame salience permutates patch indices across frames, corrupting the index-aligned exponential moving averages that prototype mergers rely upon to detect novelty and blend features.

\paragraph{4. Decoupled Online Write Latency.}
Benchmarking frame intake on an NVIDIA RTX PRO 6000 Blackwell GPU separates the shared frozen ViT-merger encode ($31.38\text{ ms/frame}$) from memory management (Figure~\ref{fig:granularity}d). \textsc{SlidingWindow} ($0.39\text{ ms}$), \textsc{Uniform-Stream} ($0.46\text{ ms}$), and \textsc{SelectStream} ($0.66\text{ ms}$) incur minimal overhead; \textsc{SEU-Mem} requires only \textbf{$2.76$--$3.09\text{ ms/frame}$} ($\mathrm{P95}=3.74\text{ ms}$, $<10\%$ of ViT encoding), outpacing prototype-updating \textsc{KeyRec} ($7.93\text{ ms}$, $\mathrm{P95}=15.32\text{ ms}$) by $2.6\times$ and attention-accumulating \textsc{H2O} ($72.49\text{ ms}$, $\mathrm{P95}=109.52\text{ ms}$) by $23\times$.

\section{Readout Dilution, Displacement, and Decoder Ceilings}
\label{sec:readout}

\subsection{Softmax Attention Dilution and Pure-Visual MMR Readout}
\label{sec:dilution}

A widespread assumption in streaming VLM design is that storing more tokens directly improves downstream QA once memory capacity increases. Varying persistent and active visual capacity across $S \in \{128, 512, 1024\}$ on \textsc{Main-96} refutes this assumption (Figure~\ref{fig:teaser}d): as $S$ doubles from $512$ to $1{,}024$, \textsc{SEU-Mem}'s ground-truth cue retention rises from $30.94\%$ to $40.83\%$ ($25.00\%$ at $S=128$), yet direct-readout accuracy \emph{falls by $-7.61\text{ pp}$} ($39.69\% \to 32.08\%$, $5.94\text{ pp}$ below even $S=128$ at $38.02\%$), while \textsc{KeyRec} drops monotonically across all three budgets ($52.60\% \to 44.79\% \to 36.98\%$).

\paragraph{Lemma 1 (Bounded-Capacity Softmax Dilution; proof in Appendix~\ref{app:lemma}).}
\emph{Suppose a readout context of $B_{\mathrm{vis}}$ visual tokens contains $m_c$ ground-truth evidence tokens and $B_{\mathrm{vis}} - m_c$ non-evidence background tokens. If query--key pre-softmax logits satisfy $q^\top k_u \le \mu_{\mathrm{bg}} + \Delta$ for evidence tokens $u \in \mathcal{C}_{\mathrm{cue}}$ and $q^\top k_v \ge \mu_{\mathrm{bg}}$ for background tokens $v \notin \mathcal{C}_{\mathrm{cue}}$ ($\Delta < \infty$), then total attention mass $\alpha(\mathcal{C}_{\mathrm{cue}})$ assigned to the evidence satisfies}
\begin{equation}
\alpha(\mathcal{C}_{\mathrm{cue}}) \le \frac{m_c e^\Delta}{m_c e^\Delta + (B_{\mathrm{vis}} - m_c)}.
\label{eq:dilution_bound}
\end{equation}
\emph{Whenever expanding $B_{\mathrm{vis}}$ adds distractor slots faster than cue tokens ($\frac{\Delta m_c}{\Delta B_{\mathrm{vis}}} < \frac{m_c}{B_{\mathrm{vis}}}$), the guaranteed attention ceiling strictly decreases at rate $\mathcal{O}(m_c e^\Delta / B_{\mathrm{vis}})$.}

Equation~\eqref{eq:dilution_bound} predicts that \emph{decoupling} storage $S=512$ from a tighter query-conditioned visual readout $B_{\mathrm{vis}} = 128 < S$ should recover accuracy on frozen snapshots without altering a single online write. Implementing pure-visual Maximal Marginal Relevance (\textbf{$\Rmmr$}, greedily selecting $32$ four-token slots maximizing relevance to the text-embedded query minus pairwise visual redundancy; Figure~\ref{fig:readout}a) raises \textsc{KeyRec} from $43.23\%$ to \textbf{$46.35\%$} ($+3.12\text{ pp}$), \textsc{SlidingWindow} $+4.17\text{ pp}$ ($43.75\%$), \textsc{Uniform-Stream} $+7.29\text{ pp}$ ($34.38\%$), \textsc{InfiniPot-V} $+7.81\text{ pp}$ ($38.02\%$), \textsc{Uniform-Prefix} $+10.42\text{ pp}$ ($41.67\%$), and pure-cue \textsc{SEU} snapshots from $37.50\%$ to \textbf{$75.00\%$}.

\subsection{Exact Four-Step Decomposition of In-Budget Metadata Displacement}
\label{sec:decomposition}

Why not expose SEU-Mem's internal headers $\mathbf{h}_k$ directly to the VLM as structured text and summary vectors inside the $B \le 512$ budget? Evaluating four readout operators across $4{,}032$ archived snapshots reveals two distinct interference mechanisms (Table~\ref{tab:readout_audit} and Figure~\ref{fig:readout}b). First, appending short per-slot timestamp tags (\textbf{$\Rsnap$}) depends on \emph{slot purity}: on pure-frame caches where cues are present, $\Rsnap$ helps (\textsc{H2O} $43.67\%\to 47.32\%$, \textsc{InfiniPot-V} $29.49\%\to 35.80\%$, pure-slot \textsc{SEU} $37.50\%\to 62.50\%$), whereas on $100\%$-mixed prototype caches such as \textsc{KeyRec}, labeling blended frames with single timestamps drops accuracy by $-5.21\text{ pp}$ ($43.23\%\to 38.02\%$).

\begin{labtable}[!t]{Readout interface comparison and exact four-step additive displacement decomposition ($\Rrel - \Rdir = \Delta_{\mathrm{trunc}} + \Delta_{\mathrm{order}} + \Delta_{\mathrm{pad}} + \Delta_{\mathrm{sem}}$) under $B \le 512$ on $56\times56$ \textsc{Main-96} (multi-choice) and \textsc{Needle-48} (open digit generation).}{tab:readout_audit}{>{\hsize=1.84\hsize}L >{\hsize=0.84\hsize}C >{\hsize=0.84\hsize}C >{\hsize=0.84\hsize}C >{\hsize=0.91\hsize}C >{\hsize=0.91\hsize}C >{\hsize=0.91\hsize}C >{\hsize=0.91\hsize}C}
\labth{Panel / Policy} & \labth{$\Rdir$} & \labth{$\Rsnap$} & \labth{$\Rmmr$} & \labth{$\Delta_{\mathrm{trunc}}$} & \labth{$\Delta_{\mathrm{order}}$} & \labth{$\Delta_{\mathrm{pad}}$} & \labth{$\Delta_{\mathrm{sem}}$} \\\labheadrule
\textsc{Main-96}: \textsc{KeyRec} & 43.23 & 38.02 & \textbf{46.35} & \textcolor{labterracotta}{\textbf{$-$9.38}} & +0.52 & $-$4.17 & $-$1.56 \\\labrowrule
\textsc{Main-96}: \textsc{H2O} & 38.54 & 40.62 & 34.38 & $-$6.25 & +1.04 & $-$2.60 & $-$0.52 \\\labrowrule
\textsc{Main-96}: \textsc{InfiniPot-V} & 30.21 & 33.85 & 38.02 & +2.60 & $-$3.65 & $-$0.52 & +1.56 \\\labrowrule
\textsc{Main-96}: \textsc{SEU-Mem} \emph{(10s)} & 37.81 & 33.85 & 34.48 & $-$4.11 & +1.98 & +0.57 & $-$0.89 \\\labrowrule
\textsc{Main-96}: \textsc{SEU-NoLink} \emph{(10s)} & 38.02 & 35.73 & 34.38 & $-$5.21 & +2.60 & \textbf{+4.17} & +1.04 \\\labgrouprule
\textsc{Needle-48}: \textsc{KeyRec} & \textbf{81.25} & \textbf{81.25} & \textbf{81.25} & 0.00 & 0.00 & 0.00 & \textcolor{labterracotta}{\textbf{$-$62.50}} \\\labrowrule
\textsc{Needle-48}: \textsc{H2O} & 77.08 & 81.25 & 81.25 & +2.08 & $-$2.08 & +4.17 & \textcolor{labterracotta}{\textbf{$-$60.42}} \\\labrowrule
\textsc{Needle-48}: \textsc{InfiniPot-V} & 79.17 & 81.25 & 81.25 & +2.08 & 0.00 & 0.00 & \textcolor{labterracotta}{\textbf{$-$64.58}} \\
\end{labtable}

Second, to audit full budgeted relational readout (\textbf{$\Rrel$}, which deducts tokenized relational header text and $4$ pseudo-visual summary vectors from the $B=512$ cap and places first/last anchors ahead of remaining slots), we construct an exact telescopic chain $\Rdir \to \Rchrono \to \Rvis \to \Rpad \to \Rrel$ whose sequential differences sum identically to $\Rrel - \Rdir$:
\begin{enumerate}
    \item $\Delta_{\mathrm{trunc}} = \mathrm{QA}(\Rchrono) - \mathrm{QA}(\Rdir)$: keeping only the reduced visual slot subset left after budget deduction, in chronological order;
    \item $\Delta_{\mathrm{order}} = \mathrm{QA}(\Rvis) - \mathrm{QA}(\Rchrono)$: switching those identical visual slots to endpoint-first ordering;
    \item $\Delta_{\mathrm{pad}} = \mathrm{QA}(\Rpad) - \mathrm{QA}(\Rvis)$: inserting token-count-matched non-numeric neutral punctuation plus $4$ mean-visual vectors;
    \item $\Delta_{\mathrm{sem}} = \mathrm{QA}(\Rrel) - \mathrm{QA}(\Rpad)$: replacing neutral padding with actual relational header text and header summary vectors.
\end{enumerate}

Table~\ref{tab:readout_audit} resolves two seemingly contradictory behaviors across tasks:
\begin{itemize}
    \item \textbf{Visual Displacement Dominates Multi-Choice QA:} On \textsc{Main-96}, \textsc{KeyRec}'s $-14.58\text{ pp}$ total loss ($95\%$ CI $[-22.40, -7.29]$, $4$ recovered vs.\ $19$ new errors across $120$ questions) stems primarily from dropping visual slots to pay for text ($\Delta_{\mathrm{trunc}} = -9.38\text{ pp}$, $[-16.15, -3.12]$) and neutral sequence padding ($\Delta_{\mathrm{pad}} = -4.17\text{ pp}$), whereas net semantic replacement is small ($\Delta_{\mathrm{sem}} = -1.56\text{ pp}$, $[-5.73, +2.60]$). Conversely, \textsc{SEU-NoLink}'s apparent $+2.60\text{ pp}$ gain under $\Rrel$ is driven almost entirely by neutral sequence padding ($\Delta_{\mathrm{pad}} = +4.17\text{ pp}$, $[+0.52, +8.33]$) rather than relational header semantics ($\Delta_{\mathrm{sem}} = +1.04\text{ pp}$, $[-2.08, +4.17]$).
    \item \textbf{Lexical Number Interference Dominates Digit Generation:} On \textsc{Needle-48}, where the early cue stays retained after truncation ($\Delta_{\mathrm{trunc}} = \Delta_{\mathrm{order}} = \Delta_{\mathrm{pad}} = 0.00\text{ pp}$ on \textsc{KeyRec}, keeping $\Rpad$ at $81.25\%$), substituting relational frame numbers and recurrence counts triggers a massive \textbf{$\Delta_{\mathrm{sem}} = -62.50\text{ pp}$} collapse on \textsc{KeyRec} ($[-75.00, -47.92]$, $0$ recovered vs.\ $30$ new errors), $-60.42\text{ pp}$ on \textsc{H2O}, and $-64.58\text{ pp}$ on \textsc{InfiniPot-V}, as the frozen $3\text{B}$ decoder copies frame-index digits from the prompt instead of reading the visual digit.
\end{itemize}

\begin{labfigure}[!t]{Readout dilution theory, four-step displacement audit, and frozen $3\text{B}$ VLM decoder ceilings. \textbf{(a)}~Theoretical upper curves from Lemma~1 ($\Delta \in \{1.5, 2.5, 3.5\}$, $m_c=12$) alongside empirical gains when compressing $512$-token snapshots into $128$ pure-visual tokens via $\Rmmr$. \textbf{(b)}~Exact four-term telescopic decomposition ($\Rrel - \Rdir$): visual truncation ($\Delta_{\mathrm{trunc}}$) and padding ($\Delta_{\mathrm{pad}}$) explain multi-choice drops on \textsc{Main-96}, whereas numeric header text ($\Delta_{\mathrm{sem}}$) causes $>60\text{ pp}$ lexical interference on \textsc{Needle-48} digit generation. \textbf{(c)}~Offline $224\times224$ oracle audit ($n=238$ streams/regime): even ground-truth event frames (\textsc{Oracle FullSpan}) cap \textsc{R2} count accuracy at $28.99\%$ ($31.51\%$ swapped), while \textsc{R3} locks onto $50.00\%$ across all five modes because reversing options $(\mathrm{A},\mathrm{B})$ flips `A' predictions from $100\%$ to $0\%$ (`B' $=100\%$), preserving $100\%$ semantic \texttt{`same'}.}{fig:readout}
\labincludegraphics[\linewidth]{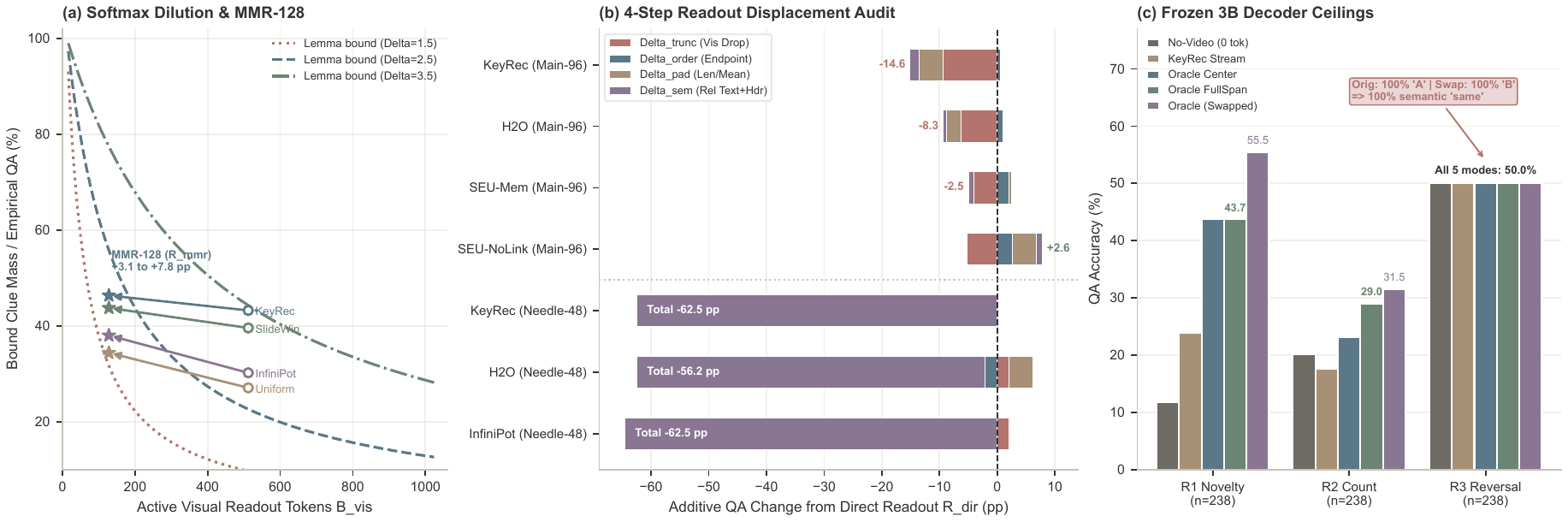}
\end{labfigure}

\subsection{Frozen 3B Decoder Ceilings Under Offline Ground-Truth Oracles}
\label{sec:decoder}

Why did every streaming method in Tables~\ref{tab:deconfound_ablation}--\ref{tab:granularity_matrix} score near $15\%$--$25\%$ on \textsc{R2} counting and \emph{identically} $50.00\%$ on \textsc{R3} state reversal? We decouple memory retention from decoder perception by feeding the frozen \texttt{Qwen2.5-VL-3B-Instruct} model ground-truth event frames directly (\textbf{\textsc{Oracle-Center}}: exact center frame per ground-truth event; \textbf{\textsc{Oracle-FullSpan}}: every frame of every ground-truth event without streaming eviction) alongside a zero-frame \textbf{\textsc{NoVideo}} control, under both original and swapped candidate option orders across $24$ streams/regime at $56\times56$ and $238$ streams/regime at $224\times224$ ($7{,}860$ diagnostic decodes; Table~\ref{tab:decoder_ceiling} and Figure~\ref{fig:readout}c).

\begin{labtable}[!t]{Offline decoder-ceiling and option-permutation audit on frozen \texttt{Qwen2.5-VL-3B-Instruct} at $224\times224$ ($n=238$ streams per regime). \emph{Swapped} reverses candidate option order and remaps ground-truth labels accordingly.}{tab:decoder_ceiling}{>{\hsize=1.95\hsize}L >{\hsize=0.81\hsize}C >{\hsize=0.81\hsize}C >{\hsize=0.81\hsize}C >{\hsize=0.81\hsize}C >{\hsize=0.81\hsize}C}
\labth{Readout Diagnostic Mode ($224\times224$)} & \labth{R1 Orig / Swap} & \labth{R2 Count Orig / Swap} & \labth{R2 Count MAE} & \labth{R3 QA Orig / Swap} & \labth{R3 `A'\% $\to$ `same'\%} \\\labheadrule
\textsc{NoVideo} \emph{(0 visual tokens)} & 11.76 / 12.18 & 20.17 / 20.17 & 1.197 & 50.00 / 50.00 & 100 $\to$ 0 \textbf{(100\%)} \\\labrowrule
\textsc{SEU-Unnorm Prior} \emph{(stream, 448 tok)} & 11.76 / 12.61 & 19.75 / 19.33 & 1.424 & 50.00 / 50.00 & 100 $\to$ 0 \textbf{(100\%)} \\\labrowrule
\textsc{KeyRec} \emph{(stream, 384\textendash{}448 tok)} & 23.95 / 52.94 & 17.65 / 18.91 & 1.504 & 50.00 / 50.00 & 100 $\to$ 0 \textbf{(100\%)} \\\labrowrule
\textsc{Oracle-Center} \emph{(exact GT centers)} & 43.70 / 53.36 & 23.11 / 27.31 & 1.206 & 50.00 / 50.00 & 100 $\to$ 0 \textbf{(100\%)} \\\labrowrule
\textsc{Oracle-FullSpan} \emph{(all GT event frames)} & \textbf{43.70 / 55.46} & \textbf{28.99 / 31.51} & \textbf{0.992} & 50.00 / 50.00 & 100 $\to$ 0 \textbf{(100\%)} \\
\end{labtable}

The oracle audit establishes two decisive boundaries:
\begin{enumerate}
    \item \textbf{Semantic Confirmation Bias on State Reversal (\textsc{R3}):} Across all $24$ streams at $56\times56$ and all $238$ streams at $224\times224$, \textsc{NoVideo}, streaming policies, \textsc{Oracle-Center}, and \textsc{Oracle-FullSpan} all score \emph{identically} $50.00\%$. Under original option ordering (\texttt{A: same}, \texttt{B: flipped}), the decoder outputs \texttt{`A'} on $100.00\%$ of streams; when options are swapped (\texttt{A: flipped}, \texttt{B: same}), \texttt{`A'} predictions drop to $0.00\%$ and \texttt{`B'} rises to $100.00\%$, keeping semantic \texttt{`same'} predictions at \textbf{$100.00\%$}. Thus the $50.00\%$ floor is not a letter-position bias nor a streaming eviction failure, but a semantic confirmation bias of the frozen $3\text{B}$ decoder when comparing two clean visual states across time.
    \item \textbf{Multi-Frame Visual Counting Ceiling (\textsc{R2}) vs.\ Genuine Eviction Headroom (\textsc{R1}):} Even when given \emph{only} ground-truth target pulses with zero distractors (\textsc{Oracle-FullSpan}), frozen $3\text{B}$ count accuracy reaches only $16.67\%$ ($\mathrm{MAE}=1.333$) at $56\times56$ and $28.99\%$ ($\mathrm{MAE}=0.992$) at $224\times224$\textemdash{}barely $8.82\text{ pp}$ above blind \textsc{NoVideo} ($20.17\%$, $\mathrm{MAE}=1.197$). By contrast, on \textsc{R1} single-cue identification, \textsc{Oracle-FullSpan} jumps to $75.00\%$ at $56\times56$ and $43.70\%$ ($55.46\%$ swapped) at $224\times224$, confirming genuine streaming retention headroom where improved write priors (\textsc{SEU-Prior} $37.50\%$ vs.\ \textsc{SEU-Unnorm} $25.00\%$ at $56\times56$; $21.43\%$ vs.\ $11.76\%$ at $224\times224$) translate directly into QA gains.
\end{enumerate}

\section{Limitations}
\label{sec:limitations}

Our study deliberately holds the multimodal backbone fixed to frozen \texttt{Qwen2.5-VL-3B-Instruct} so that every accuracy change reflects memory state, granularity, or readout formatting rather than backbone weights. Consequently, whether larger frozen decoders ($7\text{B}$--$72\text{B}$) or lightweight LoRA readout adapters resolve the semantic \texttt{`same'} collapse on \textsc{R3}, narrow the multi-frame visual counting bottleneck on \textsc{R2}, and unlock the higher internal recurrence accuracy ($65.83\%$) produced by \textsc{SEU-OR} remains an important open question. Second, while \textsc{EgoSchema-500} and \textsc{StreamingBench-1375} validate real-world egocentric and live streaming behavior, \textsc{Main-96}, \textsc{Needle-48}, and \textsc{T1-952} use procedurally rendered streams to provide exact ground-truth frame intervals and recurrence counts; natural video streams contain smoother event boundaries where fixed cosine link thresholds ($\ge 0.90$) may over-segment gradual camera pans or link repetitive backgrounds. Third, in our four-step readout audit, $\Delta_{\mathrm{trunc}}, \Delta_{\mathrm{order}}, \Delta_{\mathrm{pad}}, \Delta_{\mathrm{sem}}$ form an exact sequential telescopic identity rather than orthogonal main effects: concatenated chat tokenization introduces at most a $1$-token sequence-length residual between $\Rpad$ and $\Rrel$, and $\Delta_{\mathrm{sem}}$ bundles relational prompt text with four header vectors. Finally, in counterfactual credit assignment, $J_{\mathrm{AND}}$ shares positive support with $I_{\mathrm{OR}}$ on redundant backup pairs, top-$8$ pair prioritization retains unnormalized payload differences, and comparing \textsc{SEU-Unnorm Prior} against normalized \textsc{SEU-Prior} reflects joint development-calibrated $\tau_{\mathrm{seg}}$ ($0.01\to 0.005$) and $\beta_{\mathrm{prior}}$ ($0.35\to 0.50$) alongside $[0,1]^8$ feature scaling, whereas the pure learning effect is isolated strictly within identical normalized architectures (\textsc{BestDev} vs.\ \textsc{Step-0}).

\section{Conclusion}
\label{sec:conclusion}

We have presented a controlled systems and mechanistic investigation of bounded post-projector visual-token memory for streaming VLMs, anchored by \textbf{SEU-Mem} under a hard $2.00\text{ MiB}$ persistent byte cap and a $B \le 512$ active readout cap. Eliminating non-causal horizon leaks, sequential index-truncation collapse, and hidden $\tanh$ feature saturation ($93.75\%\to 0.00\%$) demonstrates that a zero-parameter analytical set prior (\textsc{SEU-Prior}) matches or exceeds $10$-seed offline counterfactual policy learning on downstream VLM QA, even where learning substantially sharpens internal slot recurrence headers. Crossing six policy families with spatial-temporal pooling at iso-byte parity shows that trading per-frame patches ($64\to 16$) for $3.6\times$ broader temporal coverage ($7\to 25$ timepoints) at $3\text{ ms/frame}$ write latency universally lifts long-horizon egocentric QA while exposing fundamental incompatibilities between salience patch sorting and prototype merging. Finally, decoupling storage capacity from active readout proves that softmax attention dilution and text-induced visual/lexical interference\textemdash{}alongside quantifiable frozen-decoder ceilings\textemdash{}govern how retained visual evidence translates into answers, offering actionable design principles for next-generation streaming multimodal systems.

\begin{ack}
\labstandardack
\end{ack}

\bibliography{refs}

\clearpage
\appendix

\section{Proof of Lemma 1 (Bounded-Capacity Softmax Dilution)}
\label{app:lemma}

Consider a single attention head at query readout step $T_q$ attending over $B_{\mathrm{vis}}$ active visual tokens partitioned into $m_c = |\mathcal{C}_{\mathrm{cue}}|$ ground-truth evidence tokens ($1 \le m_c < B_{\mathrm{vis}}$) and $B_{\mathrm{bg}} = B_{\mathrm{vis}} - m_c$ non-evidence background tokens $\mathcal{C}_{\mathrm{bg}} = \{1,\dots,B_{\mathrm{vis}}\}\setminus\mathcal{C}_{\mathrm{cue}}$ (absorbing any fixed text/prompt tokens into a nonnegative additive denominator constant $Z_{\mathrm{txt}} \ge 0$). Let $z_i = q^\top k_i / \sqrt{d_k}$ denote the scaled pre-softmax logit of visual token $i$. Under the bounded logit-margin assumption $\max_{u \in \mathcal{C}_{\mathrm{cue}}} z_u \le \mu_{\mathrm{bg}} + \Delta$ and $\min_{v \in \mathcal{C}_{\mathrm{bg}}} z_v \ge \mu_{\mathrm{bg}}$ ($\Delta < \infty$), total attention mass assigned to $\mathcal{C}_{\mathrm{cue}}$ satisfies:
\begin{align}
\alpha(\mathcal{C}_{\mathrm{cue}}) &= \frac{\sum_{u \in \mathcal{C}_{\mathrm{cue}}} e^{z_u}}{\sum_{u \in \mathcal{C}_{\mathrm{cue}}} e^{z_u} + \sum_{v \in \mathcal{C}_{\mathrm{bg}}} e^{z_v} + Z_{\mathrm{txt}}}
\le \frac{\sum_{u \in \mathcal{C}_{\mathrm{cue}}} e^{z_u}}{\sum_{u \in \mathcal{C}_{\mathrm{cue}}} e^{z_u} + (B_{\mathrm{vis}} - m_c) e^{\mu_{\mathrm{bg}}}}.
\end{align}
Since $x \mapsto \frac{x}{x + c}$ is strictly increasing on $x > 0$ for any $c > 0$, substituting $\sum_{u \in \mathcal{C}_{\mathrm{cue}}} e^{z_u} \le m_c e^{\mu_{\mathrm{bg}} + \Delta}$ and canceling $e^{\mu_{\mathrm{bg}}} > 0$ yields
\begin{equation}
\alpha(\mathcal{C}_{\mathrm{cue}}) \le \frac{m_c e^\Delta}{m_c e^\Delta + (B_{\mathrm{vis}} - m_c)} = \frac{1}{1 + e^{-\Delta}\bigl(\frac{B_{\mathrm{vis}}}{m_c} - 1\bigr)}.
\end{equation}
Suppose expanding active readout from $(B_{\mathrm{vis}}, m_c)$ to $(B'_{\mathrm{vis}}, m'_c)$ with $B'_{\mathrm{vis}} > B_{\mathrm{vis}}$ increases distractor slots faster than evidence tokens, i.e., $\frac{m'_c - m_c}{B'_{\mathrm{vis}} - B_{\mathrm{vis}}} < \frac{m_c}{B_{\mathrm{vis}}}$. Rearranging gives $\frac{B'_{\mathrm{vis}}}{m'_c} > \frac{B_{\mathrm{vis}}}{m_c}$, so the upper bound strictly decreases and decays as $\mathcal{O}(m_c e^\Delta / B_{\mathrm{vis}})$ as $B_{\mathrm{vis}}/m_c \to \infty$. On \textsc{Main-96}, doubling $S = B_{\mathrm{vis}}$ from $512$ to $1{,}024$ raises cue coverage by only $1.32\times$ ($30.94\%\to 40.83\%$) while doubling total visual tokens ($2.00\times$), increasing $B_{\mathrm{vis}}/m_c$ by $1.52\times$ and driving the observed $-7.61\text{ pp}$ accuracy drop ($39.69\%\to 32.08\%$). Conversely, query-conditioned $\Rmmr$ shrinks $B_{\mathrm{vis}}$ from $512$ to $128$ ($4\times$ reduction) while preserving high-similarity cue slots, contracting $B_{\mathrm{vis}}/m_c$ and lifting accuracy by $+3.12$ to $+7.81\text{ pp}$ across pure-visual baselines.\hfill$\square$

\clearpage
\section{Complete StreamingBench-1375 Subtask Reconciliation}
\label{app:streamingbench}

Table~\ref{tab:sb_subtasks} reports the complete breakdown of \textsc{StreamingBench-1375} ($355$ videos, $1{,}375$ questions) across its five official mutually exclusive benchmark categories ($353 + 303 + 193 + 159 + 367 = 1{,}375$), alongside diagnostic semantic groupings (\emph{Real-Time Perception}: $976$, \emph{Counting}: $193$, \emph{Event Order}: $87$, \emph{State Transition}: $6$). Because $71.0\%$ ($976/1{,}375$) of questions query immediate perception near $T_q$, single-tier baselines without a dedicated recent window (\textsc{Uniform-Stream}, \textsc{H2O}, \textsc{SelectStream}) gain $+3.42$ to $+4.29\text{ pp}$ overall when equipped with our two-tier layout ($2$ uncompressed recent frames $+ 23$ pooled slots). For \textsc{SEU}, pooling consistently improves multi-step \emph{Event Understanding} ($64.78\% \to 68.55\%$, $+3.77\text{ pp}$) and \emph{Attribute Recognition} ($75.25\% \to 76.57\%$), balanced by a $-2.73\text{ pp}$ trade-off on fine spatial \emph{Object Recognition} ($72.48\% \to 69.75\%$).

\begin{labtable}[!htb]{Official five-task and semantic-group accuracy ($\%$) on \textsc{StreamingBench-1375} ($224\times224$, $\le 2.00\text{ MiB}$, $B \le 512$). Official categories partition all $1{,}375$ questions without overlap.}{tab:sb_subtasks}{>{\hsize=2.02\hsize}L >{\hsize=0.84\hsize}C >{\hsize=0.84\hsize}C >{\hsize=0.84\hsize}C >{\hsize=0.86\hsize}C >{\hsize=0.84\hsize}C >{\hsize=0.86\hsize}C >{\hsize=0.90\hsize}C}
\labth{Policy \& Granularity Mode} & \labth{Action (353)} & \labth{Attrib.\ (303)} & \labth{Count (193)} & \labth{EvUnd (159)} & \labth{Object (367)} & \labth{EvOrd (87)} & \labth{All (1,375)} \\\labheadrule
\textsc{Uniform-Stream} \emph{(Full)} & 62.32 & 69.64 & 38.86 & 66.04 & 66.21 & 65.52 & 62.11 \\\labrowrule
\textsc{Uniform-Stream} \emph{(Pool-496)} & 67.14 & 74.59 & 38.86 & 66.67 & 70.03 & 71.26 & 65.53 \\\labrowrule
\textsc{SlidingWindow} \emph{(Full)} & \textbf{71.67} & \textbf{78.55} & 31.09 & \textbf{76.73} & 73.30 & \textbf{75.86} & \textbf{68.51} \\\labrowrule
\textsc{SlidingWindow} \emph{(Pool-496)} & 66.86 & 77.56 & 36.27 & 73.58 & 73.57 & 74.71 & 67.49 \\\labrowrule
\textsc{H2O} \emph{(Full)} & 68.27 & 73.93 & 29.53 & 66.04 & 71.66 & 66.67 & 64.73 \\\labrowrule
\textsc{H2O} \emph{(Pool-496)} & 68.56 & \textbf{78.55} & 36.79 & 73.58 & \textbf{73.84} & 74.71 & 68.29 \\\labrowrule
\textsc{KeyRec} \emph{(Full)} & 67.71 & 76.57 & \textbf{41.45} & 72.96 & 71.39 & 73.56 & 67.56 \\\labrowrule
\textsc{KeyRec} \emph{(Pool-496)} & 67.71 & 77.56 & 38.34 & 72.96 & 71.93 & 73.56 & 67.49 \\\labrowrule
\textsc{KeyRec} \emph{(Pool-448)} & 70.25 & 77.89 & 37.82 & 73.58 & 72.48 & 73.56 & 68.36 \\\labrowrule
\textsc{SelectStream} \emph{(Full)} & 60.62 & 67.33 & 40.41 & 67.92 & 62.94 & 66.67 & 60.73 \\\labrowrule
\textsc{SelectStream} \emph{(Pool-480)} & 68.27 & 73.93 & 33.68 & 69.81 & 68.94 & 71.26 & 65.02 \\\labgrouprule
\textsc{SEU-Unnorm Prior} \emph{(Full)} & 67.42 & 75.25 & 34.72 & 64.78 & 72.48 & 68.97 & 65.60 \\\labrowrule
\textsc{SEU-Unnorm Prior} \emph{(Pool-496)} & 67.14 & 76.57 & 33.16 & 68.55 & 69.75 & 67.82 & 65.31 \\\labrowrule
\textsc{SEU-Unnorm Prior} \emph{(Pool-448)} & 67.99 & 75.25 & 34.20 & 66.04 & 68.12 & 65.52 & 64.51 \\\labrowrule
\textsc{SEU-Unnorm Trained} \emph{(Full, 10s)} & 66.40 & 74.98 & 35.65 & 66.04 & 71.99 & 68.97 & 65.37 \\\labrowrule
\textsc{SEU-Unnorm Trained} \emph{(Pool-496, 10s)} & 67.14 & 76.73 & 32.54 & 68.62 & 69.67 & 68.28 & 65.24 \\
\end{labtable}

\clearpage
\section{Ten-Seed Optimization Dynamics and \texorpdfstring{$224\times224$}{224x224} Zero-Shot Transfer}
\label{app:transfer}

Table~\ref{tab:epoch_transfer} documents epoch-by-epoch test progression ($0$--$3$ epochs) on $56\times56$ alongside $10$-seed zero-shot transfer of scale-normalized \textsc{SEU} checkpoints ($56\times56$-trained weights applied without fine-tuning to $224\times224$ post-projector streams) across \textsc{T1-952}, $224\times224$ \textsc{Needle-48}, and \textsc{EgoSchema-500} ($42$ consumer modes $\times 1{,}500$ videos $= 63{,}000$ mode-video evaluations). Two patterns stand out: (i)~on $224\times224$ \textsc{T1-952}, terminal counterfactual training substantially raises $1{,}000$-frame long-offset cue retention ($45.07\% \to 56.00\%$ full-frame; $57.47\% \to 69.25\%$ pooled) while keeping aggregate QA within $[-0.26, +0.05]\text{ pp}$ of \textsc{Step-0}; and (ii)~on $224\times224$ \textsc{Needle-48}, pooled \textsc{SEU-Prior} achieves \textbf{$100.00\%$ cue retention} ($95.00\%$ on \textsc{BestDev}), confirming that its lower digit-generation QA ($18.75\%$ vs.\ $20.83\%$ full-frame) stems from compressing spatial digit strokes from $64$ to $16$ tokens rather than temporal eviction.

\begin{labtable}[!htb]{Scale-normalized $10$-seed epoch progression ($56\times56$) and zero-shot $224\times224$ transfer summary across \textsc{T1-952}, $224\times224$ \textsc{Needle-48}, and \textsc{EgoSchema-500}. Exact $p$-values use two-sided $2^{10}$ paired sign-flip tests across the $10$ seeds.}{tab:epoch_transfer}{>{\hsize=2.00\hsize}L >{\hsize=1.12\hsize}C >{\hsize=0.72\hsize}C >{\hsize=0.72\hsize}C >{\hsize=0.88\hsize}C >{\hsize=0.56\hsize}C}
\labth{Dataset / Representation / Stage} & \labth{QA \% ($\pm$ Seed SD)} & \labth{Ret.\ (\%)} & \labth{Off-1k (\%)} & \labth{$\Delta(\text{BestDev}-\text{Step0})$} & \labth{Sign $p$} \\\labheadrule
$56\text{px}$ \textsc{Main-96}: \textsc{SEU-OR} Ep0 $\to$ Ep1 / Ep2 / Ep3 & 40.78 $\to$ 40.89 / 40.73 / 40.47 & 69.08 $\to$ 70.91 & \textemdash{} & $-$0.42 pp (BestDev) & 0.6172 \\\labrowrule
$56\text{px}$ \textsc{Main-96}: \textsc{SEU-M\"obius} Ep0 $\to$ Ep1 / Ep2 / Ep3 & 40.78 $\to$ 39.43 / 39.74 / 39.79 & 69.08 $\to$ 68.73 & \textemdash{} & $-$1.20 pp (BestDev) & 0.0625 \\\labgrouprule
$224\text{px}$ \textsc{T1-952} (\textsc{Full}): \textsc{Prior} / \textsc{Step-0} / \textsc{BestDev} & \textbf{33.19} / 32.72 (0.94) / 32.77 (0.49) & 75.49 / 67.45 / 63.44 & 41.78 / 45.07 / \textbf{56.00} & +0.05 pp [$-$0.70, +0.81] & 0.9004 \\\labrowrule
$224\text{px}$ \textsc{T1-952} (\textsc{Pool}): \textsc{Prior} / \textsc{Step-0} / \textsc{BestDev} & \textbf{33.72} / 33.42 (0.42) / 33.16 (0.22) & \textbf{77.68} / 76.32 / 76.80 & 44.98 / 57.47 / \textbf{69.25} & $-$0.26 pp [$-$0.46, $-$0.07] & 0.0469 \\\labrowrule
$224\text{px}$ \textsc{Needle-48} (\textsc{Full}): \textsc{Prior} / \textsc{Step-0} / \textsc{BestDev} & \textbf{20.83} / 19.38 (2.21) / 19.58 (1.76) & 89.58 / 85.83 / 89.79 & 89.58 / 85.83 / 89.58 & +0.20 pp & \textemdash{} \\\labrowrule
$224\text{px}$ \textsc{Needle-48} (\textsc{Pool}): \textsc{Prior} / \textsc{Step-0} / \textsc{BestDev} & 18.75 / 16.88 (0.66) / 16.46 (0.66) & \textbf{100.0} / 95.62 / 95.00 & \textbf{100.0} / 95.21 / 91.67 & $-$0.42 pp & \textemdash{} \\\labrowrule
$224\text{px}$ \textsc{EgoSchema-500} (\textsc{Full}): \textsc{Prior} / \textsc{Step-0} / \textsc{BestDev} & \textbf{44.80} / 44.50 (1.13) / \textbf{44.80} (0.90) & \textemdash{} & \textemdash{} & +0.30 pp [$-$0.38, +1.02] & 0.4414 \\\labrowrule
$224\text{px}$ \textsc{EgoSchema-500} (\textsc{Pool}): \textsc{Prior} / \textsc{Step-0} / \textsc{BestDev} & 47.20 / 47.12 (0.53) / \textbf{47.38} (0.58) & \textemdash{} & \textemdash{} & +0.26 pp [$-$0.22, +0.72] & 0.3633 \\
\end{labtable}

\clearpage
\section{Byte Accounting, Active-Token Occupancy, and Statistical Protocol}
\label{app:protocol}

\paragraph{Exact Persistent Byte Ledger ($|\mathcal{M}_t|_{\mathrm{bytes}} \le 2{,}097{,}152\text{ B}$).}
Every tensor and scalar resident in $\mathcal{M}_t$ is tallied in exact bytes:
\begin{itemize}
    \item \textbf{$56\times56$ Normalized \textsc{SEU} ($K_{\mathrm{rec}}=32, K=95, m=4$):} recent visual FIFO $32 \times 4 \times 2048 \times 2 = 524{,}288\text{ B}$ $+$ timestamps $256\text{ B}$ $+$ event visual bank $95 \times 4 \times 2048 \times 2 = 1{,}556{,}480\text{ B}$ $+$ $16\text{-B}$ four-scalar headers $1{,}520\text{ B}$ $+$ $\mathbf{p}_{\mathrm{prev}}$ $4{,}096\text{ B}$ $+$ online \texttt{float32} weights ($2{,}442 \times 4 = 9{,}768\text{ B}$; $0\text{ B}$ for \textsc{SEU-Prior}) $+$ $128\text{-B}$ container overhead $= \mathbf{2{,}096{,}536\text{ B}}$ (\textsc{SEU-Prior}: $2{,}086{,}768\text{ B}$), strictly inside $2.00\text{ MiB}$ ($2{,}097{,}152\text{ B}$).
    \item \textbf{$224\times224$ \textsc{Pool-496} ($K_{\mathrm{rec}}=2, m_{\mathrm{raw}}=64; K=23, m=16$):} recent FIFO $2 \times 64 \times 2048 \times 2 + 16 = 524{,}304\text{ B}$ $+$ pooled bank $23 \times 16 \times 2048 \times 2 = 1{,}507{,}328\text{ B}$ $+$ headers $368\text{ B}$ $+$ $\mathbf{p}_{\mathrm{prev}}$ $4{,}096\text{ B}$ $+$ online weights $9{,}768\text{ B}$ $+$ container overhead $= \mathbf{2{,}048{,}124\text{ B}}$ ($2{,}036{,}768\text{ B}$ for zero-parameter baselines).
    \item \textbf{$224\times224$ \textsc{Pool-448} ($K_{\mathrm{rec}}=2, K=20, m=16$):} $524{,}304 + 1{,}310{,}720 + 320 + 4{,}096 + 9{,}768 + \text{overhead} = \mathbf{1{,}850{,}952\text{ B}}$, delivering exact $448$-token active readout parity across $500/500$ \textsc{EgoSchema} videos, $952/952$ \textsc{T1} videos, and $355/355$ terminal \textsc{StreamingBench} states.
\end{itemize}

\paragraph{Paired Bootstrap and Holm--Bonferroni Multiplicity Control.}
All video-level confidence intervals use $10{,}000$ paired resamples at the video cluster level (stratified by regime on \textsc{Main-96} and \textsc{T1-952}, preserving multi-question correlations within each video). For $10$-seed learned arms, video-level CIs first average predictions across the $10$ seeds within each video before resampling videos, while seed-level inference uses exact $2^{10}=1{,}024$ paired sign-flip permutations across seeds. Within each benchmark family ($6$ policy families comparing \textsc{Pool-496} vs.\ \textsc{Full-Frame}), two-sided paired $p$-values are adjusted via the step-down Holm--Bonferroni procedure: on \textsc{StreamingBench-1375}, \textsc{SelectStream} ($p_{\mathrm{Holm}}=0.0034$), \textsc{Uniform-Stream} ($p_{\mathrm{Holm}}=0.0076$), and \textsc{H2O} ($p_{\mathrm{Holm}}=0.0077$) remain significant at $\alpha=0.01$; on \textsc{T1-952}, \textsc{Uniform-Stream} ($p_{\mathrm{Holm}}=6.1\times 10^{-16}$) and \textsc{SelectStream} ($p_{\mathrm{Holm}}=4.7\times 10^{-4}$) remain highly significant after multiplicity correction.
\end{document}